\documentclass[10pt,twocolumn,letterpaper]{article}
\usepackage[T1]{fontenc}%
\usepackage[pagenumbers]{cvpr}
\usepackage{cuted}
\usepackage{multirow}
\usepackage{colortbl}
\usepackage{microtype}

\usepackage{amsthm}
\newtheorem{proposition}{Proposition}
\usepackage{capt-of}

\usepackage{algorithm}
\usepackage[noend]{algpseudocode}
\algrenewcommand\algorithmiccomment[1]{\hfill{\color{gray}\footnotesize$\triangleright$ #1}}

\usepackage{stfloats}
\usepackage[normalem]{ulem}
\usepackage{catchfile}
\definecolor{cvprblue}{rgb}{0.21,0.49,0.74}
\usepackage[pagebackref,breaklinks,colorlinks,allcolors=cvprblue]{hyperref}
\usepackage[capitalize]{cleveref}
\crefname{section}{Sec.}{Secs.}
\Crefname{section}{Section}{Sections}
\crefname{table}{Tab.}{Tabs.}
\Crefname{table}{Table}{Tables}
\crefname{figure}{Fig.}{Figs.}
\Crefname{figure}{Figure}{Figures}
\crefname{equation}{Eq.}{Eqs.}
\Crefname{equation}{Equation}{Equations}
\crefname{algorithm}{Alg.}{Algs.}
\Crefname{algorithm}{Algorithm}{Algorithms}

\def\confName{CVPR}
\def\confYear{2027}

\title{Fitting Execution Length to Inference Time\\for Asynchronous Visuomotor Policies}
\author{
Han Liu$^{1*}$\qquad Zesen Zhao$^{2*}$\qquad Boyuan Zheng$^{2}$\qquad Hui Shen$^{2}$\qquad Joyce Chai$^{2}$\qquad Z. Morley Mao$^{3}$\\[3pt]
{\normalsize $^{1}$Independent Researcher, Singapore\qquad $^{2}$University of Michigan\qquad $^{3}$University of Southern California}\\[2pt]
{\small $^{*}$Equal contribution}\qquad{\small\url{https://still-tech.github.io/fit/}}
}

\newsavebox{\tabBCbox}\newsavebox{\tabAzero}
\begin{document}
\twocolumn[{%
\renewcommand\twocolumn[1][]{#1}%
\maketitle
\begin{center}
\includegraphics[width=0.90\linewidth]{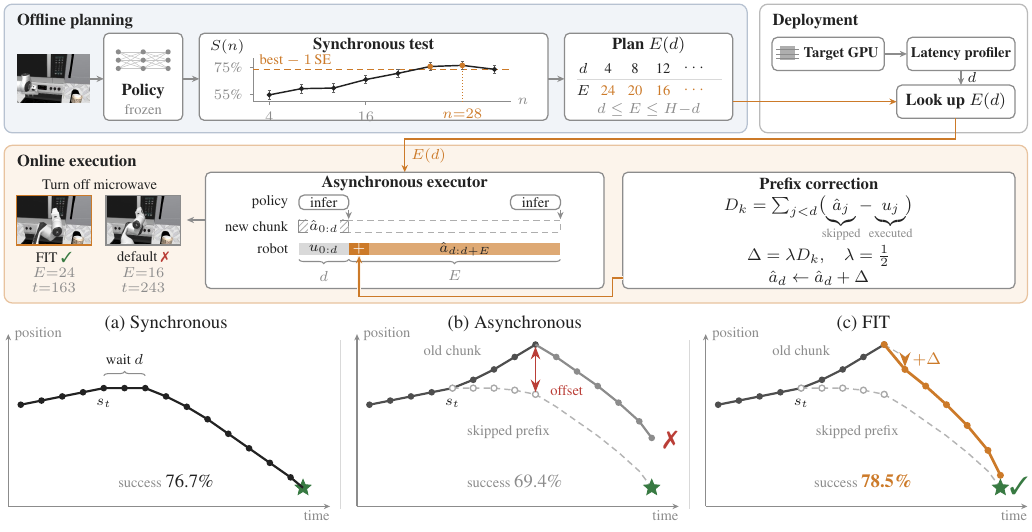}
\captionof{figure}{\textbf{FIT plans the execution length offline and corrects each chunk online.} Bottom: schematic trajectories and aligned inference/execution intervals. The new chunk uses the earlier input $o_s$; FIT selects the execution length and corrects the resulting offset.}
\label{fig:teaser}
\end{center}
\vspace{2pt}
}]

\begin{abstract}
Large pretrained visuomotor policies are advancing rapidly, but inference latency limits their deployment in the real world. Asynchronous inference overlaps policy computation with robot execution, yet it can underperform synchronous execution, and faster inference can lower success further. We trace this gap to a start-point mismatch: the arriving chunk assumes its skipped prefix was executed, while the robot followed the previous chunk. Our prefix correction adjusts the first executed increment using the displacement difference between that prefix and the commands issued during inference. After correction, asynchronous success follows the synchronous success curve at $d+E$, where $d$ is inference delay and $E$ is execution length, both in control steps. FIT applies this correction without retraining and selects the longest execution length with near-optimal success predicted by this curve. Because shorter delays permit longer execution at the same predicted success, the curve and measured latency also determine how many robots can share a GPU. Across six policies on LIBERO-10 and RoboCasa, FIT reduces the per-delay-step slope of the success gap to the synchronous curve by 85\%. On RoboCasa, FIT raises a world action model's success by 6.3 percentage points over the official default with 21\% fewer inference calls. On a shared GPU, FIT serves twice as many robots as the official default.
\end{abstract}

\section{Introduction}
\label{sec:intro}

Robots continue to interact with the physical world while their policies compute, making inference delay a barrier to deploying larger pretrained visuomotor policies~\cite{groot15,pi05,xwam}. Synchronous execution pauses the robot during inference, whereas asynchronous execution overlaps generation of the next action chunk with execution of the current one. Ideally, asynchronous execution would remove these pauses without losing success.

However, overlapping inference with execution can create a start-point mismatch. The arriving chunk assumes its skipped prefix was executed, while the robot followed the previous chunk during inference. Under incremental control, this mismatch leaves a position offset that persists through the rest of the chunk. We introduce FIT to correct this mismatch and match execution length to inference delay. Its prefix correction adjusts the first executed increment using the displacement difference between the skipped prefix and issued commands. We compare synchronous and asynchronous execution at the same window end $n=d+E$, where $d$ is inference delay and $E$ is execution length in control steps. At this matched end, FIT's correction closes a 13.0 percentage point gap for a pretrained world action model and restores synchronous success (\cref{tab:ablation}b).

\begin{figure}[t]
\centering
\includegraphics[width=\linewidth]{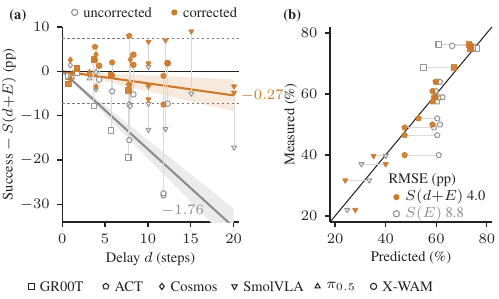}
\caption{\textbf{Corrected success follows the synchronous curve at the window end.} (a) Success minus $S(d{+}E)$; gray lines link runs at the same $(d,E)$, and dashed lines mark sampling noise ($\pm1.96$ median s.e.). (b) Measured against predicted success at 20 operating points run after their synchronous curves.}
\label{fig:law}
\end{figure}

\begin{figure*}[t]
\centering
\includegraphics[width=\linewidth]{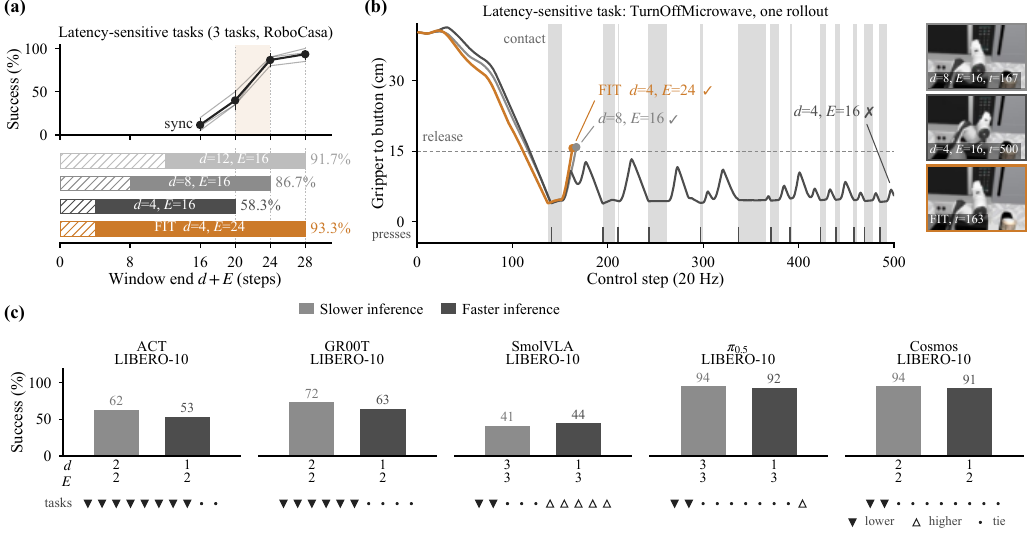}
\caption{\textbf{Faster inference calls for longer execution.} (a, b) Three latency-sensitive RoboCasa tasks, 60 episodes per point. (c) LIBERO-10 at fixed $E$ without correction; markers show per-task change.}
\label{fig:faster}
\end{figure*}

After FIT's prefix correction, asynchronous success follows the synchronous success curve at the window end, $A(d,E)\approx S(d+E)$ (\cref{fig:law}). A synchronous curve measured once predicts corrected success at operating points not yet run, with a root mean squared error of 4.0 percentage points. Inference delay therefore acts like executing $d$ more actions per chunk. At a fixed execution length, faster inference moves the window end earlier along this curve and can lower success: on RoboCasa button tasks, a world action model's success drops from 91.7\% to 58.3\%. While the best window end remains feasible, every step saved in inference calls for one more step of execution (\cref{fig:faster}).

Offline, FIT selects the longest execution length whose predicted success is near-optimal; online, it applies prefix correction to each arriving chunk (\cref{fig:teaser}). FIT requires no retraining, and its correction adds no inference calls. Applied after generation, the correction leaves policy inputs and sampling unchanged and also supports single-pass policies such as action chunking with Transformers (ACT)~\cite{act}. We derive the half-gain correction from the hand-over recursion and prove a success-loss bound for length selection under bounded prediction error.

Robots sharing a GPU must each execute long enough for it to serve the others; the same synchronous curve and a latency measurement therefore bound the number of robots per GPU. Conversely, this bound sets the inference latency target for serving a given number of robots. Existing robot-serving systems~\cite{armory,robion} schedule requests to meet latency targets; FIT links execution length and serving capacity to task success.

We evaluate six policies spanning action-chunking Transformers, vision--language--action models, and world action models on LIBERO-10~\cite{libero} and RoboCasa~\cite{robocasa}. FIT reduces the per-delay-step slope of the success gap to the synchronous curve by 85\%. On RoboCasa, FIT raises a world action model's success by 6.3 percentage points over the official default with 21\% fewer inference calls. On a shared GPU, FIT serves twice as many robots and completes 2.5 times as many successful tasks per hour as the official default. With moving objects in LIBERO-Dynamic~\cite{liberodyn}, FIT raises $\pi_{0.5}$ success by 5.8 percentage points over the official default and exceeds real-time chunking (RTC)~\cite{rtc} with one fifth of its inference calls. We further evaluate FIT on RoboCasa365 and deploy it with ACT on a real UR7e arm. Across three real-robot tasks, FIT achieves 62.2\% success, compared with 54.4\% for the official default and 42.2\% for temporal ensembling.

Our contributions are as follows:
\begin{itemize}\setlength{\itemsep}{0pt}\setlength{\parskip}{0pt}
\item We identify the start-point mismatch of asynchronous execution and correct it after generation, without retraining or additional inference calls.
\item We show that, after correction, asynchronous success follows the synchronous curve at the window end, $A(d,E)\approx S(d+E)$, across six policies, so that one synchronous curve predicts operating points not yet run.
\item FIT turns this relation into an execution-length rule with a conditional success-loss bound, and into a bound on robots per GPU and the inference latency a target fleet requires.
\end{itemize}

\section{Related Work}
\label{sec:related}

Prior asynchronous methods improve chunk consistency through aggregation~\cite{act,smolvla}, candidate selection~\cite{bid}, or generation-time prefix constraints, as in RTC~\cite{rtc,ttrtc,paint,freebar}; these strategies have also been compared for world action models~\cite{wamrt}. VLASH rolls the robot state forward, while FutureRTC predicts execution-time states and observations~\cite{vlash,futurertc}; RAPAC-DP conditions generation on pending actions~\cite{rapacdp}. EagleVLA addresses prediction-execution misalignment through a learned future representation~\cite{eaglevla}. FIT computes its hand-over correction after generation from the skipped prefix and issued commands, leaving policy inputs unchanged.

Execution-side methods refine generated actions using learned residuals or dynamic features~\cite{a2c2,dcdp}, target-motion estimates~\cite{ppc}, control feedback~\cite{apex}, or trajectory fitting~\cite{vlarail}. Classical predictor and networked-control methods compensate delay by accounting for inputs in flight~\cite{smith1957,artstein1982,liu2007npc}. FIT derives its hand-over correction from the displacement difference between the discarded policy prefix and the issued command history.

Execution-horizon methods adapt replanning using attention or predicted speed~\cite{autohorizon,pace}, generation stability and inter-chunk continuity~\cite{chunktrust}, or perturbation sensitivity~\cite{pices}. TISED analyzes task-level speed--quality trade-offs under lossy acceleration~\cite{tised}, while concurrent work studies the coupling between execution horizon and sampling depth~\cite{coupling}. FIT uses a synchronous success curve and measured delay to select execution length, without fitting asynchronous outcomes or changing action generation.

Armory and Robion improve multi-robot serving through scheduling, batching, and GPU resource allocation~\cite{armory,robion}. FIT uses synchronous task success and measured inference latency to choose execution lengths and bound the number of robots served per GPU.

\section{Method}
\label{sec:method}

\subsection{Asynchronous execution and prefix mismatch}
\label{sec:method-execution}
\label{sec:method-error}

A frozen policy $\pi$ maps observation $o_s$ to a length-$H$ action chunk, with inference delay $d$ measured in control steps. Asynchronous execution follows the old chunk while waiting (\cref{fig:teaser}): request $k$ is issued at $s_k$, arrives at $s_k+d$, and supplies the suffix $\hat a_{d:d+E}$; the next request is issued at $s_k+E$. Continuous execution with at most one request in flight requires $d\le E$ and $d+E\le H$. We call $E$ the execution length (the execution horizon of RTC~\cite{rtc}) and $n=d+E$ the window end. Synchronous execution waits for inference, then executes the first $n$ actions; its task success defines $S(n)$.

The new prefix differs from the commands issued while waiting, so the suffix starts from a displaced position. For the position analysis, write $\hat a_i$ and $u_t$ for planned and issued arm increments in the same additive coordinates, with $u_t$ including earlier corrections. Their cumulative difference is
\begin{equation}
D_k=\sum_{i<d}(\hat a_i-u_{s_k+i}).
\label{eq:prefix-displacement}
\end{equation}
Under additive motion $x_{t+1}=x_t+u_t$, executing the fixed suffix gives
\begin{equation}
x_{s_k+d+m}=\hat x_{s_k+d+m}-D_k,\quad m=0,\ldots,E,
\label{eq:persistent-position-error}
\end{equation}
where $\hat x$ is the integrated reference path of the new chunk. Identical suffix increments preserve this offset. The new chunk itself is consistent with its observation; it is executed from a position the robot never reached, so the error lies in the hand-over rather than in the policy.

\begin{algorithm}[t]
\caption{Asynchronous execution with FIT. Orange lines are the only changes to a plain asynchronous loop.}
\label{alg:fit}
\small
\begin{algorithmic}[1]
\Require frozen policy $\pi$, synchronous curve $\hat S$, inference delay $d$, gain $\lambda=\tfrac12$
\State {\color{orange!85!black}$E\gets E_{\mathrm{FIT}}(d)$ from $\hat S$} \Comment{\cref{eq:fit-length-selection}, offline}
\State initialize $s,\hat a$ and issued history $u$ \Comment{startup in the Appendix}
\Loop
  \For{$m=d,\ldots,d+E-1$} \Comment{control step $t=s+m$}
    \If{$m=E$} issue request $\pi(o_{s+E})$ without waiting \Comment{before line 6 if $E=d$} \EndIf
    \If{$m=d$} {\color{orange!85!black}$\hat a_d\gets\hat a_d+\lambda M\sum_{i<d}(\hat a_i-u_{s+i})$} \EndIf
    \State execute $u_{s+m}\gets\hat a_m$
  \EndFor
  \State $s\gets s+E$;\ $\hat a\gets$ chunk returned by the request issued at $s$ \Comment{arrives at $s+d$}
\EndLoop
\end{algorithmic}
\end{algorithm}

\subsection{Prefix correction}
\label{sec:method-correction}

FIT corrects the first executed action using the prefix discrepancy:
\begin{equation}
\hat a_d\leftarrow
\hat a_d+\lambda M\sum_{i<d}(\hat a_i-u_{s_k+i}),
\qquad\lambda=\tfrac12.
\label{eq:prefix-correction}
\end{equation}
On the full action vectors, $M$ selects incremental arm-pose components and preserves the generated gripper command. The correction uses the generated chunk and issued history, adding no policy queries. With exact additive execution and an unclipped correction, the corrected position $x^{\mathrm c}$ has local residual, for $m=1,\ldots,E$,
\begin{equation}
x^{\mathrm c}_{s_k+d+m}-\hat x_{s_k+d+m}
=-(1-\lambda)D_k.
\label{eq:residual-offset}
\end{equation}
Full correction therefore restores the local reference position; half gain retains half the offset.

Repeated hand-overs introduce feedback. When $E=d$, the next request is issued before the current correction, which then enters its inference prefix. In a one-step correction model,
\begin{equation}
D_{k+1}=r_{k+1}-\lambda\varphi D_k,
\label{eq:handover-recursion}
\end{equation}
where $r_{k+1}$ is the remaining prefix discrepancy and $\varphi=1$ for $E=d$, or $0$ for $E>d$ without clipping; clipping and carry-over give intermediate $\varphi$. For $\lambda\varphi<1$, the steady-state bounded-input gain from $r_k$ to the correction is $\lambda/(1-\lambda\varphi)$. Half gain is the largest gain keeping this factor at most one for every $\varphi\in[0,1]$, and thus retains the smallest local residual under this constraint. We test the geometric effect and repeated feedback in the experiments. Derivations, clipping and carry-over, rotation handling, and initialization are detailed in the Appendix.

\begin{table*}[t]
\caption{\textbf{FIT improves success or saves compute across six policies.} Success (\%) and equivalent inference calls per episode, averaged over delays. Gray: concurrent work; bold: best in the upper block. $^\dagger$Call-count midpoint ($\pm1$ call); $^\ddagger$adapted to asynchronous execution; n/a: not applicable.}
\label{tab:main}
\centering\footnotesize\setlength{\tabcolsep}{3.4pt}
\begin{tabular}{@{}lcccccccccccc@{}}
\toprule
 & \multicolumn{2}{c}{X-WAM} & \multicolumn{2}{c}{Cosmos Policy} & \multicolumn{2}{c}{GR00T N1.5} & \multicolumn{2}{c}{$\pi_{0.5}$} & \multicolumn{2}{c}{SmolVLA} & \multicolumn{2}{c}{ACT} \\
 & \multicolumn{2}{c}{RoboCasa} & \multicolumn{2}{c}{LIBERO-10} & \multicolumn{2}{c}{LIBERO-10} & \multicolumn{2}{c}{LIBERO-10} & \multicolumn{2}{c}{LIBERO-10} & \multicolumn{2}{c}{LIBERO-10} \\
\cmidrule(lr){2-3}\cmidrule(lr){4-5}\cmidrule(lr){6-7}\cmidrule(lr){8-9}\cmidrule(lr){10-11}\cmidrule(lr){12-13}
Method & Succ.$\uparrow$ & Comp.$\downarrow$ & Succ.$\uparrow$ & Comp.$\downarrow$ & Succ.$\uparrow$ & Comp.$\downarrow$ & Succ.$\uparrow$ & Comp.$\downarrow$ & Succ.$\uparrow$ & Comp.$\downarrow$ & Succ.$\uparrow$ & Comp.$\downarrow$ \\
\midrule
Official default & 70.6 & 22.8 & 92.2 & 26.2 & 64.9 & 32.8 & 90.2 & 57.5 & 30.4 & 122 & 29.7 & \textbf{17.4} \\
\multicolumn{13}{@{}l}{\textit{Prior methods}} \\
TE~\cite{act} & 72.6 & 347 & 90.9 & 278 & 65.7 & 354 & 92.7 & 277 & 34.8 & 442 & 28.8 & 451 \\
RTC~\cite{rtc} & 68.4 & 113 & 89.9 & 692 & 66.7 & 236 & 92.0 & 384 & \textbf{36.7} & 346 & n/a & n/a \\
AutoHorizon~\cite{autohorizon} & 69.4$^{\ddagger}$ & \textbf{16.9}$^\dagger$ & 92.2 & 28.4$^\dagger$ & 70.9 & 65.2$^\dagger$ & 91.8 & 37.1$^\dagger$ & 30.4 & 149$^\dagger$ & n/a & n/a \\
\midrule
\rowcolor{orange!12}FIT (ours) & \textbf{76.9} & 18.0 & \textbf{97.2} & \textbf{24.7} & \textbf{72.8} & \textbf{30.5} & \textbf{92.8} & \textbf{35.5} & 30.9 & \textbf{21.7} & \textbf{51.2} & 26.6 \\
\midrule
\multicolumn{13}{@{}l}{\textit{Concurrent work, for reference}} \\
\rowcolor{gray!8}ChunkTrust~\cite{chunktrust} & 70.0$^{\ddagger}$ & 76.6$^\dagger$ & 92.9 & 176$^\dagger$ & 68.4 & 71.4$^\dagger$ & 92.5 & 125$^\dagger$ & 22.6 & 54.2$^\dagger$ & n/a & n/a \\
\rowcolor{gray!8}FreeBar~\cite{freebar} & 71.2$^{\ddagger}$ & 45.5 & 92.8 & 37.1 & 67.3 & 47.4 & 92.7 & 38.0 & 25.4 & 35.7 & n/a & n/a \\

\bottomrule
\end{tabular}
\end{table*}

\subsection{Configuring execution from synchronous success}
\label{sec:method-selection}

Correction preserves the executed index range $[d,d+E)$, whose maximum action age matches synchronous execution with $n=d+E$; with $\lambda=1$ and $E>d$, the pose at the window end equals that of synchronously executing the first $d+E$ actions. Every gain leaves request times and the age of each executed action unchanged, so the success that correction restores does not come from fresher information. Across policies, corrected asynchronous success $A(d,E)$ follows the synchronous curve at this window end (\cref{fig:law}):
\begin{equation}
A(d,E)\approx S(d+E).
\label{eq:success-prediction}
\end{equation}
With half gain, the retained offset $(1-\lambda)D_k$ lasts only until the next chunk, which is planned from a new observation of the actual pose; offsets therefore do not accumulate across chunks except through the hand-over feedback of \cref{eq:handover-recursion}. FIT uses this empirical relationship to reuse one synchronous curve across inference delays.

Let $\hat S(n)$ be measured synchronous success and $\sigma(n)=\sqrt{\hat S(n)(1-\hat S(n))/N_n}$ its binomial standard error from $N_n$ episodes. Let $\mathcal F(d)$ contain the lengths in a fixed candidate grid satisfying the timing constraints. Estimates at untested window ends are linearly interpolated. FIT selects the longest length whose predicted success is within one standard error of the best candidate:
\begin{equation}
\begin{aligned}
n^\star(d)
&\in\arg\max_{n:\,n-d\in\mathcal F(d)}\hat S(n),\\
E_{\mathrm{FIT}}(d)
&=\max\Bigl\{E\in\mathcal F(d):\\
&\quad\hat S(d+E)\ge
\hat S(n^\star(d))-\sigma(n^\star(d))
\Bigr\}.
\end{aligned}
\label{eq:fit-length-selection}
\end{equation}
This minimizes the call rate $1/E$ among candidates meeting the prediction threshold, without target-configuration asynchronous success labels.

\begin{proposition}[Conditional selection guarantee]
\label{prop:selection}
Suppose $|A(d,E)-\hat S(d+E)-b(d)|\le\eta$ for every candidate, where $b(d)$ is independent of $E$. Then
\begin{equation}
A(d,E_{\mathrm{FIT}})\ge
\max_{E\in\mathcal F(d)}A(d,E)
-\sigma(n^\star(d))-2\eta.
\label{eq:selection-bound}
\end{equation}
Moreover, every $E\in\mathcal F(d)$ within $\sigma(n^\star(d))-2\eta$ of the best success satisfies $E\le E_{\mathrm{FIT}}(d)$, so FIT issues no more calls than any such length.
\end{proposition}
\noindent\textit{Proof sketch.} The offset $b(d)$ does not change the ranking of $E$ at fixed $d$, and $\hat S(d+E)+b(d)$ lies within $\eta$ of $A(d,E)$; both statements follow from the tolerance rule in \cref{eq:fit-length-selection}. The loss is thus controlled by the synchronous tolerance and the prediction error; the full proof is in the Appendix.

Let $\hat n$ maximize $\hat S$ over tested window ends. If $2d\le\hat n$, then $\hat n$ is feasible, so $n^\star(d)=\hat n$ and the longest tolerated window end $n^\dagger$ does not depend on $d$. Up to the candidate grid, $E_{\mathrm{FIT}}(d)=n^\dagger-d$: each step saved in inference permits one more execution step. For $R$ robots sharing a GPU with fixed request time $d$, serial service, and staggered requests, the no-queue condition is $Rd\le E$. At this window end,
\begin{equation}
R\le\frac{n^\dagger}{d}-1,
\qquad
d\le\frac{n^\dagger}{R+1}.
\label{eq:robots-per-gpu}
\end{equation}
Because corrected success no longer depends on $d$ once $2d\le\hat n$, further acceleration buys robots per GPU rather than success per robot. The same synchronous curve therefore guides execution length, serving capacity, and target inference time. \Cref{alg:fit} summarizes the executor.

\section{Experiments}
\label{sec:exp}

We first test whether synchronous curves predict corrected asynchronous success and evaluate the resulting execution-length choices (\cref{sec:exp-law}). We then compare FIT's success and compute (\cref{sec:exp-main}), ablate prefix correction and length selection (\cref{sec:exp-ablation}), and evaluate moving scenes and deployment on shared GPUs and a real robot (\cref{sec:exp-scene,sec:exp-deployment}).

\subsection{Setup}
\label{sec:exp-setup}

\begin{figure*}[t]
\centering
\includegraphics[width=\linewidth]{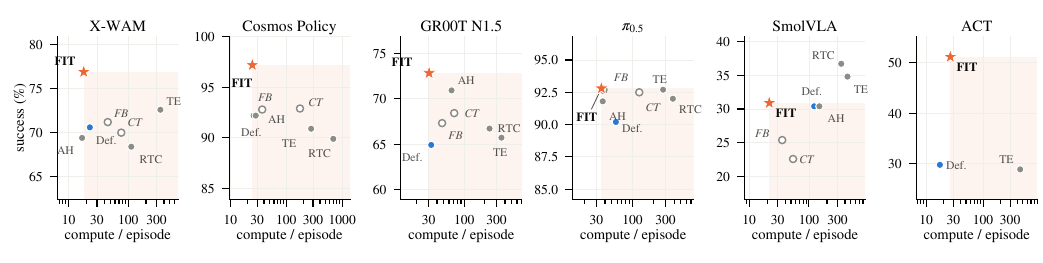}
\caption{\textbf{FIT dominates the shaded region of success and compute.} One point per method in \cref{tab:main}; the horizontal axis is cost-weighted equivalent inference calls per episode. Blue: official default; hollow, italic: concurrent work. Def.: official default; AH: AutoHorizon; CT: ChunkTrust; FB: FreeBar.}
\label{fig:budget}
\end{figure*}

We evaluate ACT, GR00T N1.5, SmolVLA, $\pi_{0.5}$, Cosmos Policy, and X-WAM~\cite{act,groot15,smolvla,pi05,cosmos,xwam}, covering both single-pass prediction and iterative sampling. The benchmarks are LIBERO-10~\cite{libero}, LIBERO-Dynamic~\cite{liberodyn}, 24 RoboCasa tasks~\cite{robocasa}, and the 18 Atomic-Seen tasks of RoboCasa365~\cite{robocasa365}; LIBERO-Dynamic evaluates continuously moving objects. ACT is trained on the LIBERO-10 demonstrations, while the other policies use released checkpoints for the corresponding benchmarks (Appendix).

Simulation control runs at 20\,Hz, with inference delays injected in control steps. FIT uses the execution-length rule in the Method and a default correction gain of $\lambda=0.5$. Each synchronous curve is measured once per policy and benchmark and reused across all inference delays.

We report simulation task success and equivalent inference calls per episode, weighted by request time:
\begin{equation}
C_{\mathrm{eq}}=\sum_k\frac{c_k}{c_{\pi,\mathrm{base}}},
\label{eq:equivalent-calls}
\end{equation}
where $c_k$ is the median wall time per request for the method issuing request $k$, and $c_{\pi,\mathrm{base}}$ is that of a plain request of the same policy. Main comparisons average over tested delays with equal weight. Success differences are paired by initial state and delay and reported with 95\% cluster-bootstrap intervals; full evaluation procedures are in the Appendix.

Baselines include the official default, temporal ensembling (TE)~\cite{act}, RTC~\cite{rtc}, AutoHorizon~\cite{autohorizon}, and concurrent work ChunkTrust and FreeBar~\cite{chunktrust,freebar}; RTC uses our reproduction. For each policy, methods share checkpoints, tasks, initial states, and delays while retaining their own execution-length or chunk-transition rules.

\begin{table*}[t]
\centering\footnotesize
\sbox{\tabBCbox}{\setlength{\tabcolsep}{5pt}%
\begin{tabular}[t]{@{}lcccc@{}}
\toprule
\textbf{(b)} & X-WAM & GR00T N1.5 & SmolVLA & ACT \\
\cmidrule(lr){2-2}\cmidrule(lr){3-3}\cmidrule(lr){4-4}\cmidrule(lr){5-5}
$(d,E)$ & $(12,20)$ & $(7,9)$ & $(10,15)$ & $(8,16)$ \\
\midrule
Synchronous, same $n$ & 73.8 & 75.3 & 33.3 & 44.0 \\
Asynchronous & 60.8 & 60.0 & 26.0 & 27.0 \\
\rowcolor{orange!12}+ correction (ours) & \textbf{75.0} & \textbf{75.0} & \textbf{37.7} & \textbf{50.0} \\
\quad random direction & 56.3 & 47.7 & 24.0 & 37.5 \\
\quad reversed & 45.0 & 28.7 & 14.0 & 17.5 \\
\bottomrule
\end{tabular}\hspace{2.2em}
\begin{tabular}[t]{@{}lcc@{}}
\toprule
\textbf{(c)} & GR00T N1.5 & ACT \\
\cmidrule(lr){2-2}\cmidrule(lr){3-3}
$(d,E)$ & $(7,9)$ & $(8,16)$ \\
\midrule
Synchronous, same $n$ & 75.3 & 44.0 \\
Asynchronous & 60.0 & 27.0 \\
\rowcolor{orange!12}+ correction (ours) & \textbf{75.0} & \textbf{50.0} \\
RTC & 59.7 & n/a \\
Pinned prefix / blending & 49.3 & 27.5 \\
Future-state input & 13.3 & 4.5 \\
\bottomrule
\end{tabular}}%
\sbox{\tabAzero}{\setlength{\tabcolsep}{0pt}\begin{tabular}{@{}lcccccccc@{}}\toprule
\textbf{(a)} & \multicolumn{2}{c}{X-WAM} & \multicolumn{2}{c}{$\pi_{0.5}$} & \multicolumn{2}{c}{SmolVLA} & \multicolumn{2}{c}{ACT} \\
\cmidrule(lr){2-3}\cmidrule(lr){4-5}\cmidrule(lr){6-7}\cmidrule(lr){8-9}
Method & Succ.$\uparrow$ & Comp.$\downarrow$ & Succ.$\uparrow$ & Comp.$\downarrow$ & Succ.$\uparrow$ & Comp.$\downarrow$ & Succ.$\uparrow$ & Comp.$\downarrow$ \\
\midrule
Official default & 70.6 & 22.8 & 90.2 & 57.5 & 30.4 & 122 & 29.7 & 17.4 \\
Select $E$ only & 71.3 & 18.7 & 92.7 & 35.8 & 28.1 & 22.6 & 42.0 & 28.3 \\
Correction only & 75.5 & 22.1 & 92.0 & 55.9 & \textbf{36.6} & 121 & 38.7 & \textbf{16.5} \\
\rowcolor{orange!12}FIT (both) & \textbf{76.9} & \textbf{18.0} & \textbf{92.8} & \textbf{35.5} & 30.9 & \textbf{21.7} & \textbf{51.2} & 26.6 \\
\bottomrule
\end{tabular}}%
\setlength{\tabcolsep}{\dimexpr(\wd\tabBCbox-\wd\tabAzero)/16\relax}%
\begin{tabular}{@{}lcccccccc@{}}
\toprule
\textbf{(a)} & \multicolumn{2}{c}{X-WAM} & \multicolumn{2}{c}{$\pi_{0.5}$} & \multicolumn{2}{c}{SmolVLA} & \multicolumn{2}{c}{ACT} \\
\cmidrule(lr){2-3}\cmidrule(lr){4-5}\cmidrule(lr){6-7}\cmidrule(lr){8-9}
Method & Succ.$\uparrow$ & Comp.$\downarrow$ & Succ.$\uparrow$ & Comp.$\downarrow$ & Succ.$\uparrow$ & Comp.$\downarrow$ & Succ.$\uparrow$ & Comp.$\downarrow$ \\
\midrule
Official default & 70.6 & 22.8 & 90.2 & 57.5 & 30.4 & 122 & 29.7 & 17.4 \\
Select $E$ only & 71.3 & 18.7 & 92.7 & 35.8 & 28.1 & 22.6 & 42.0 & 28.3 \\
Correction only & 75.5 & 22.1 & 92.0 & 55.9 & \textbf{36.6} & 121 & 38.7 & \textbf{16.5} \\
\rowcolor{orange!12}FIT (both) & \textbf{76.9} & \textbf{18.0} & \textbf{92.8} & \textbf{35.5} & 30.9 & \textbf{21.7} & \textbf{51.2} & 26.6 \\
\bottomrule
\end{tabular}\\[8pt]
\usebox{\tabBCbox}
\vspace{4pt}
\caption{\textbf{FIT's correction raises success; length selection changes the success--compute trade-off.} (a) Component ablations: success (\%) and equivalent calls per episode, averaged over delays. (b) Correction directions. (c) Hand-over treatments. Bold: best asynchronous point estimate. Additional policies and operating points are in the Appendix.}
\label{tab:ablation}
\end{table*}

\subsection{Synchronous curves predict corrected asynchronous performance}
\label{sec:exp-law}

Prefix correction brings asynchronous success close to each policy's synchronous success at the same window end, $S(d+E)$ (\cref{fig:law}a). Pooled over six policies, the slope of the success gap relative to this reference changes from $-1.76$ to $-0.27$ percentage points per delay step, an 85\% reduction in magnitude. All 33 corrected operating points lie within 1.96 standard errors of $S(d+E)$.

The synchronous curve also predicts success in subsequent asynchronous tests (\cref{fig:law}b). We measure the synchronous curves first, then evaluate 20 asynchronous operating points of ACT, SmolVLA, GR00T, and X-WAM. Predictions from $S(d+E)$ have a root mean squared error of 4.0 percentage points, compared with 8.8 points for $S(E)$.

Faster inference can lower success at a fixed execution length (\cref{fig:faster}). On three latency-sensitive RoboCasa tasks, reducing $d$ from 12 to 4 at $E=16$ lowers X-WAM success from 91.7\% to 58.3\%, with repeated button presses in the illustrated rollout. The window end moves from 28 to 20, where synchronous execution itself succeeds in only 40.0\% of episodes. FIT applies prefix correction and extends $E$ to 24, restoring the original window end and reaching 93.3\% success. On LIBERO-10, the same fixed-$E$ speed-up without correction costs ACT and GR00T 9 percentage points each; policies with flatter synchronous curves do not exhibit the same decline.

\subsection{FIT improves the success--compute trade-off}
\label{sec:exp-main}

On RoboCasa, FIT improves X-WAM success over the official default by 6.3 percentage points (paired 95\% interval $[3.4,9.7]$) while reducing equivalent calls by 21\% (\cref{tab:main,fig:budget}). Its success advantage over the other baselines ranges from 4.3 to 8.5 points, with positive paired intervals throughout. AutoHorizon occupies a point with fewer equivalent calls and lower success.

FIT also directly supports ACT, which predicts an entire action chunk in a single forward pass, without changing action generation. Among the prior methods in \cref{tab:main}, only TE provides an applicable comparison for ACT. FIT raises ACT success by 21.5 percentage points, with more equivalent calls per episode (\cref{tab:main,fig:budget}): ACT's synchronous curve peaks below its default window end, so FIT shortens execution instead of lengthening it.

On the other LIBERO-10 policies, FIT achieves the highest success and fewest equivalent calls on Cosmos Policy and GR00T, with success rates of 97.2\% and 72.8\%, respectively. For $\pi_{0.5}$ and SmolVLA, whose synchronous performance is relatively flat at long windows, equivalent calls fall by 38\% and 82\% relative to the default; SmolVLA's success is below TE and RTC.

On RoboCasa365, FIT raises $\pi_{0.5}$ success from 52.5\% to 58.8\% (paired 95\% interval $[0.6,12.1]$) with one sixth of the official default's equivalent calls. GR00T's synchronous curve peaks at the default execution length, which FIT retains; success is 50.0\%, compared with 50.3\% for the default. Full results are in the Appendix.

\begin{table}[t]
\caption{\textbf{Prefix correction retains gains under object motion.} (a) ACT at $d=E=12$, 200 episodes per cell. $S(24)$: synchronous success; Async.: uncorrected; +corr.: half-gain correction. (b) LIBERO-Dynamic. Success is in \%; compute is equivalent calls per episode.}
\label{tab:scene}
\centering\footnotesize\setlength{\tabcolsep}{4pt}
\begin{tabular}{@{}p{\dimexpr.25\linewidth-1.5\tabcolsep\relax}*{3}{>{\centering\arraybackslash}p{\dimexpr.25\linewidth-1.5\tabcolsep\relax}}@{}}
\toprule
\textbf{(a)} & \multicolumn{3}{c}{Controlled object motion, ACT} \\
\cmidrule(lr){2-4}
$v$ (cm/s) & $S(24)$ & Async. & +corr. \\
\midrule
0 & 44.0 & 23.5 & \textbf{45.0} \\
2 & 24.0 & 13.0 & \textbf{19.0} \\
5 & 7.5 & 4.0 & \textbf{7.0} \\
\midrule[\heavyrulewidth]
\multicolumn{2}{@{}l}{\textbf{(b)}} & \multicolumn{2}{c}{$\pi_{0.5}$, LIBERO-Dynamic} \\
\cmidrule(lr){3-4}
\multicolumn{2}{@{}l}{Method} & Succ.$\uparrow$ & Comp.$\downarrow$ \\
\midrule
\multicolumn{2}{@{}l}{Official default} & 50.8 & 80.6 \\
\multicolumn{2}{@{}l}{TE} & 48.6 & 416 \\
\multicolumn{2}{@{}l}{RTC (our reproduction)} & 52.5 & 495 \\
\rowcolor{orange!12}\multicolumn{2}{@{}l}{FIT} & \textbf{56.6} & 99.4 \\
\bottomrule
\end{tabular}
\end{table}

\subsection{Correction restores success; length selection controls the call rate}
\label{sec:exp-ablation}

Prefix correction raises success at both the default and selected execution lengths (\cref{tab:ablation}a), adding 4.9 and 5.6 percentage points on X-WAM, respectively. Length selection follows the shape of each synchronous curve: it saves calls where the curve is flat at long windows and raises success where it peaks at shorter ones, as for ACT (29.7\% to 42.0\%). On SmolVLA, selection alone reduces equivalent calls to about one fifth of the default while lowering success by 2.3 percentage points. On ACT, adding correction after length selection raises success by another 9.2 points.

The correction direction computed from the prefix discrepancy outperforms equal-norm random and reversed directions (\cref{tab:ablation}b). Across ten operating points on five policies, it exceeds the random direction by 11.5--29.5 percentage points; the reversed direction is always worst.

Prefix correction also outperforms other hand-over treatments (\cref{tab:ablation}c): it raises success over RTC by 15.3 percentage points on GR00T and over action blending by 22.5 points on ACT. Our RTC reproduction also stays near the uncorrected level on X-WAM (63.8\% vs.\ 60.8\%). Replacing only the robot-state input with a privileged future state from a shadow environment, with the original image and frozen checkpoint, reduces success to 13.3\% on GR00T and 4.5\% on ACT: without retraining, a state input that disagrees with the image input fails, whereas FIT leaves policy inputs unchanged. It also combines with TE and reproductions of VLASH~\cite{vlash} and A2C2~\cite{a2c2}, raising ACT success in 11 of 12 settings (Appendix).

Earlier gain sweeps (Appendix) show similar success at $\lambda=0.5$ and $0.75$. Half gain moderates alternating command feedback at $E=d$, consistent with the hand-over recursion (\cref{eq:handover-recursion}). With ACT at $d=E=8$, the centered correlation between adjacent XYZ prefix discrepancies changes from $-0.866$ at full gain to $-0.468$ at half gain; at $d=8$, $E=16$, neither gain shows this strong negative correlation. In matched runs with 200 episodes per cell, success at $d=E=8$ is 44.5\%, 57.5\%, and 48.5\% without, with half, and with full correction (full minus half: $-9.0$ points, 95\% interval $[-18.0,1.5]$); at $E=16$, full minus half is $-2.5$ points ($[-10.0,6.0]$), so switching to full gain when $E>d$ brings no measurable benefit.

\begin{figure}[t]
\centering
\includegraphics[width=\linewidth]{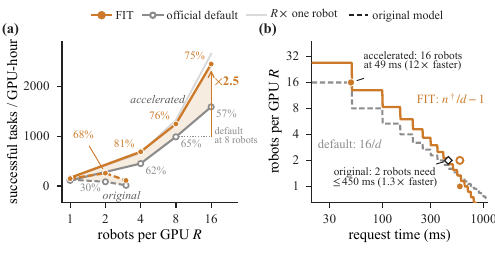}
\caption{\textbf{FIT serves more robots per GPU.} (a) Successful tasks per GPU-hour; labels: success (\%). (b) Robots supported versus request time. Hollow markers include brief waits.}
\label{fig:robots}
\end{figure}

\subsection{Correction retains gains under object motion}
\label{sec:exp-scene}

Prefix-corrected asynchronous execution outperforms uncorrected execution at all three controlled motion speeds (\cref{tab:scene}a). We fix ACT at $d=E=12$ and prescribe horizontal target motion at 0, 2, and 5\,cm/s, stopping at gripper contact, lifting, or the workspace boundary. At 2\,cm/s, correction raises success from 13.0\% to 19.0\%; at 5\,cm/s, the synchronous reference and corrected asynchronous execution achieve 7.5\% and 7.0\%, respectively. The gain from correction shrinks with speed (21.5, 6.0, and 3.0 points), consistent with position correction not recovering object motion during inference; corrected execution nonetheless stays close to the synchronous reference at every speed.

On LIBERO-Dynamic, FIT raises $\pi_{0.5}$ success over the official default by 5.8 percentage points (paired 95\% interval $[2.5,9.0]$; \cref{tab:scene}b). Compared with RTC, success is 4.1 points higher (interval $[0.7,7.1]$), with approximately one fifth of its equivalent calls. Relative to $S(d+E)$, the residual slope falls from $-2.30$ to $-0.36$ points per delay step after correction, consistent with the window-end relation under continuous object motion.

\subsection{Deployment evaluation}
\label{sec:exp-deployment}
\label{sec:exp-robots}
\label{sec:exp-real}

\paragraph{Shared-GPU serving.}

We evaluate shared-GPU serving with the original and accelerated X-WAM stacks, whose single-request times are approximately 0.53\,s and 0.05\,s (Appendix). Multi-robot simulations use measured request times, batch size 1, and staggered round-robin scheduling (\cref{fig:robots}). The original stack's no-queue bound is one robot; at two robots, the official default falls from 66.7\% to 29.6\% success, while FIT keeps 68.3\% with one to two waiting steps per chunk. FIT completes 258 successful tasks per GPU-hour, about twice the official default's single-robot configuration.

On the accelerated stack, FIT serves 16 robots at 75.0\% success, with a total of three waiting control steps over 120 episodes. It completes 2{,}444 successful tasks per GPU-hour, 2.5 times the official default's eight-robot no-queue configuration, which reaches 65.0\% success and 986 successful tasks per GPU-hour. Inverting the capacity bound, serving two robots without queuing requires the original model's request time to be at most 450\,ms (\cref{fig:robots}b).

\paragraph{Real robot.}

\begin{figure}[t]
\centering
\includegraphics[width=\linewidth,clip]{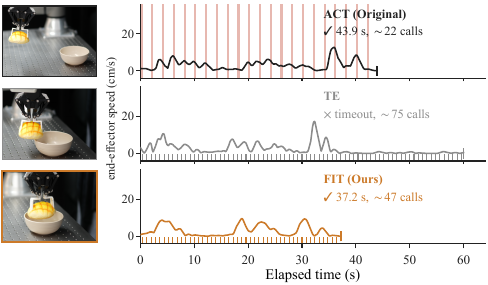}
\caption{\textbf{Representative real-robot bread placement.} End-effector speed of ACT with the official default (``Original''), TE, and FIT; completion time and inference calls are shown.}
\label{fig:real}
\end{figure}

We deploy ACT on a UR7e arm with a DH AG95 gripper at 20\,Hz, evaluating bread placement in a bowl, button pressing followed by a return to the start, and cup placement on a coaster (\cref{fig:real}). The inference delay is $d=8$ steps; the official default uses $E=24$, and FIT selects $E=16$ from ACT's synchronous curve in simulation. Each method is evaluated for 30 trials per task.

FIT achieves 62.2\% overall success, compared with 54.4\% for the official default and 42.2\% for TE (\cref{tab:real}). In the representative bread rollout (\cref{fig:real}), FIT completes the task in 37.2\,s, compared with 43.9\,s for the official default, while TE times out. Mean wall-clock time is lower than both baselines on all three tasks, with reductions of 15.2\%--17.5\% relative to the official default.

\begin{table}[t]
\caption{\textbf{FIT improves real-robot success and task time.} Successes out of 30 trials and mean wall-clock time (s) per task; times average all trials, with timeouts counted as 60\,s. Overall: success (\%) and mean time over 90 trials. Higher success and lower time are better.}
\label{tab:real}
\centering\footnotesize\setlength{\tabcolsep}{3.2pt}
\begin{tabular}{@{}lcccccccc@{}}
\toprule
 & \multicolumn{2}{c}{Bread} & \multicolumn{2}{c}{Button} & \multicolumn{2}{c}{Cup} & \multicolumn{2}{c}{Overall} \\
\cmidrule(lr){2-3}\cmidrule(lr){4-5}\cmidrule(lr){6-7}\cmidrule(l){8-9}
Method & Succ. & Time & Succ. & Time & Succ. & Time & Succ. & Time \\
\midrule
Official default & 12 & 45.2 & \textbf{20} & 32.7 & 17 & 49.2 & 54.4 & 42.4 \\
TE & 11 & 51.3 & 10 & 41.1 & 17 & 55.6 & 42.2 & 49.3 \\
\rowcolor{orange!12}FIT & \textbf{17} & \textbf{37.3} & \textbf{20} & \textbf{27.5} & \textbf{19} & \textbf{41.7} & \textbf{62.2} & \textbf{35.5} \\
\bottomrule
\end{tabular}
\end{table}

\section{Conclusion}
\label{sec:conclusion}

After prefix correction, asynchronous success follows the synchronous curve at the window end, $A(d,E)\approx S(d+E)$. FIT corrects chunk hand-overs using the displacement difference between the discarded prefix and issued commands, then selects execution length from a single synchronous curve without retraining. Across six policies, correction reduces the magnitude of the pooled success-gap slope relative to the synchronous reference by 85\% compared with uncorrected execution. The same synchronous curve and measured inference time guide three deployment choices: execution length, robots per GPU, and the inference latency required for a target fleet size. Configuring asynchronous deployment thus reduces to measuring one synchronous curve and one request time.

FIT targets incremental pose control; absolute-target interfaces anchored at source observations can realize full prefix correction under the corresponding coordinate and exact-tracking assumptions, while force-control interfaces require a different correction operator (Appendix). Position correction cannot recover object motion or contact events during inference. At $E=d$, corrections enter the next request's prefix, so gain choice must account for repeated hand-over feedback. Execution-length selection inherits the sampling error of the synchronous curve. Shared-GPU results come from simulations driven by measured request times with batch-1 serving, and serving two robots with the original stack requires brief waits; the real-robot evaluation covers ACT on three tasks.

\section*{LLM Usage Statement}
We used LLM-based assistants (Claude, Anthropic; GPT models via Codex, OpenAI) in both the research and the writing. In the research, they helped implement and debug evaluation code and baseline reproductions, launch and monitor simulation jobs, analyze results, and produce figure scripts. In the writing, they helped draft and edit text in all sections, check consistency between text and tables, and provide internal critique. The authors directed the research, checked the reported numbers against experiment records, and take full responsibility for all content.

{\small
\bibliographystyle{ieeenat_fullname}
\bibliography{refs}
}

\clearpage
\appendix
\makeatletter\newcommand{\tabinput}[1]{\input{#1} }\makeatother
\renewcommand{\thetable}{S\arabic{table}}\setcounter{table}{0}
\renewcommand{\thefigure}{S\arabic{figure}}\setcounter{figure}{0}
\renewcommand{\theequation}{S\arabic{equation}}\setcounter{equation}{0}
\renewcommand{\topfraction}{0.85}\renewcommand{\bottomfraction}{0.6}\renewcommand{\textfraction}{0.1}
\renewcommand{\floatpagefraction}{0.85}\renewcommand{\dbltopfraction}{0.85}\renewcommand{\dblfloatpagefraction}{0.85}
\setcounter{topnumber}{3}\setcounter{bottomnumber}{2}\setcounter{totalnumber}{5}\setcounter{dbltopnumber}{3}
\setlength{\textfloatsep}{10pt plus 2pt minus 2pt}\setlength{\dbltextfloatsep}{10pt plus 2pt minus 2pt}
\twocolumn[{\centering{\Large\bfseries \thetitle\par}\vspace{0.5em}{\large Appendix\par}\vspace{1.4em}}]

This appendix contains the full component ablation on all six policies, prefix correction under variable delay, its combination with temporal ensembling and training-based methods, and RTC at the execution lengths of FIT (\cref{supp:experiments}). \Cref{supp:experiments} also reports additional benchmarks with per-task results and all shared-GPU configurations. \Cref{supp:theory} gives the complete derivations, \cref{supp:curves} the synchronous curves, the effect of their sampling error on the selected lengths, and prospective operating points, and \cref{supp:protocol} the implementation and evaluation details. A reference implementation of prefix correction, execution-length selection, and the capacity bound is available at \url{https://github.com/Detachm/fit-async}.

\section{Additional experiments}
\label{supp:experiments}

\subsection{Component ablation}
\label{supp:ablation}

\Cref{supp:tab:components} extends Table~2(a) to all six policies. For Cosmos Policy and GR00T N1.5, FIT uses the official execution lengths, so ``Select $E$ only'' coincides with the official default and ``Correction only'' with FIT. For the other four policies, ``Select $E$ only'' runs the official executor without correction at the lengths FIT selects by Eq.~(7).

\begin{table*}[!tb]
\centering\footnotesize\setlength{\tabcolsep}{3.4pt}
\caption{Component ablation on all six policies. Success (\%) and equivalent inference calls per episode, averaged over delays. Select $E$ only: the official executor without correction at the execution lengths of FIT.}
\label{supp:tab:components}
\begin{tabular}{@{}lcccccccccccc@{}}
\toprule
 & \multicolumn{2}{c}{X-WAM} & \multicolumn{2}{c}{Cosmos Policy} & \multicolumn{2}{c}{GR00T N1.5} & \multicolumn{2}{c}{$\pi_{0.5}$} & \multicolumn{2}{c}{SmolVLA} & \multicolumn{2}{c}{ACT} \\
\cmidrule(lr){2-3}\cmidrule(lr){4-5}\cmidrule(lr){6-7}\cmidrule(lr){8-9}\cmidrule(lr){10-11}\cmidrule(lr){12-13}
Method & Succ. & Comp. & Succ. & Comp. & Succ. & Comp. & Succ. & Comp. & Succ. & Comp. & Succ. & Comp. \\
\midrule
Official default & 70.6 & 22.8 & 92.2 & 26.2 & 64.9 & 32.8 & 90.2 & 57.5 & 30.4 & 122 & 29.7 & 17.4 \\
Select $E$ only & 71.3 & 18.7 & 92.2 & 26.2 & 64.9 & 32.8 & 92.7 & 35.8 & 28.1 & 22.6 & 42.0 & 28.3 \\
Correction only & 75.5 & 22.1 & 97.2 & 24.7 & 72.8 & 30.5 & 92.0 & 55.9 & 36.6 & 121 & 38.7 & 16.5 \\
FIT (both) & 76.9 & 18.0 & 97.2 & 24.7 & 72.8 & 30.5 & 92.8 & 35.5 & 30.9 & 21.7 & 51.2 & 26.6 \\
\midrule
Episodes per method & \multicolumn{2}{c}{4320} & \multicolumn{2}{c}{900} & \multicolumn{2}{c}{1500} & \multicolumn{2}{c}{600} & \multicolumn{2}{c}{1800} & \multicolumn{2}{c}{4200} \\
\bottomrule
\end{tabular}
\end{table*}
\paragraph{Robustness of the selected lengths for ACT.}
\label{supp:actrefit}
We re-measured ACT's synchronous curve with the evaluation setup of Tables~1--3 (\cref{supp:tab:curves}, ACT ``selection''). Eq.~(7) then selects $E=16,16,12,12,12,8,12$ at $d=1,2,3,4,6,8,12$, compared with $E=16$ at $d\le8$ in Table~1. FIT reaches 52.5\% with these lengths and 51.2\% with those of Table~1; the difference is $+1.4$ points (95\% interval $[-0.5,3.3]$). With the re-selected lengths (\cref{supp:tab:actrefit}), FIT is 22.8 points above the official default ($[13.1,33.5]$) with 33.4 equivalent calls per episode; length selection alone reaches 44.5\%, and adding correction raises it by 8.0 points ($[4.4,11.6]$).

\begin{table}[!htb]
\centering\footnotesize\setlength{\tabcolsep}{4pt}
\caption{ACT on LIBERO-10 with the execution lengths re-selected from the re-measured synchronous curve. Success (\%) and equivalent calls per episode, averaged over delays; 4200 episodes per method.}
\label{supp:tab:actrefit}
\begin{tabular}{@{}lcc@{}}
\toprule
Method & Succ. & Comp. \\
\midrule
Official default & 29.7 & 17.4 \\
Select $E$ only & 44.5 & 35.4 \\
Correction only & 38.7 & 16.5 \\
FIT (both) & \textbf{52.5} & 33.4 \\
\bottomrule
\end{tabular}
\end{table}

\paragraph{Paired differences.}
\Cref{supp:tab:xwampaired} lists FIT minus each method of Table~1 on all six policies, paired by delay, task, initial state, and seed (initial-state group on X-WAM), with 95\% intervals from 5000 cluster-bootstrap resamples (\cref{supp:evaluation}).

\begin{table*}[!tb]
\centering\footnotesize\setlength{\tabcolsep}{4pt}
\caption{FIT minus each method of Table~1. Success difference (pp) with 95\% interval.}
\label{supp:tab:xwampaired}
\begin{tabular}{@{}lcccccc@{}}
\toprule
Method & X-WAM & Cosmos Policy & GR00T N1.5 & $\pi_{0.5}$ & SmolVLA & ACT \\
\midrule
Official default & $+6.3$ $[3.4,9.7]$ & $+5.0$ $[2.7,7.7]$ & $+7.9$ $[4.9,10.8]$ & $+2.7$ $[0.7,4.8]$ & $+0.5$ $[-3.4,4.6]$ & $+21.5$ $[12.6,31.3]$ \\
TE & $+4.3$ $[1.5,7.3]$ & $+6.3$ $[4.1,8.7]$ & $+7.1$ $[3.2,10.8]$ & $+0.2$ $[-2.8,3.2]$ & $-3.9$ $[-11.1,4.3]$ & $+22.4$ $[11.6,33.5]$ \\
RTC & $+8.5$ $[4.1,13.9]$ & $+7.3$ $[4.7,10.0]$ & $+6.1$ $[3.2,9.1]$ & $+0.8$ $[-1.8,3.5]$ & $-5.8$ $[-10.8,-0.9]$ & n/a \\
AutoHorizon & $+7.5$ $[4.6,10.6]$ & $+5.0$ $[2.7,7.7]$ & $+1.9$ $[-0.7,4.5]$ & $+1.0$ $[-1.5,3.5]$ & $+0.5$ $[-3.4,4.6]$ & n/a \\
ChunkTrust & $+6.9$ $[3.2,11.3]$ & $+4.3$ $[2.4,6.3]$ & $+4.4$ $[1.8,6.8]$ & $+0.3$ $[-2.0,2.5]$ & $+8.3$ $[2.5,13.9]$ & n/a \\
FreeBar & $+5.7$ $[2.4,9.9]$ & $+4.4$ $[2.2,7.0]$ & $+5.5$ $[2.8,8.3]$ & $+0.2$ $[-2.3,2.7]$ & $+5.4$ $[0.4,11.0]$ & n/a \\
\midrule
Paired episodes & 4320 & 900 & 1500 & 600 & 1800 & 4200 \\
\bottomrule
\end{tabular}
\end{table*}

\subsection{Correction direction}
\label{supp:direction}

\begin{figure*}[!tb]
\centering
\includegraphics[width=\linewidth]{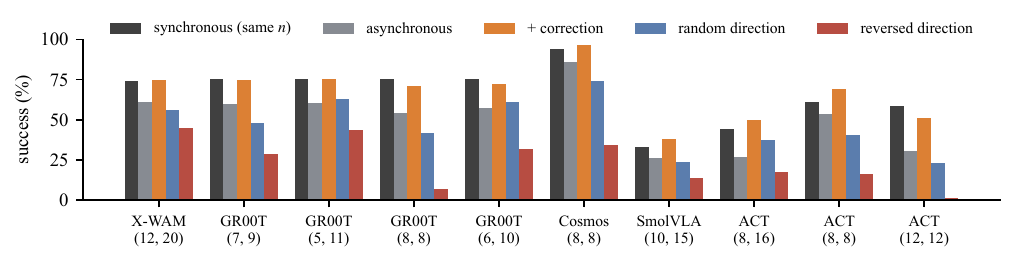}
\caption{Correction directions at the ten operating points of \cref{supp:tab:directions}. Success (\%).}
\label{supp:fig:directions}
\end{figure*}

\Cref{supp:tab:directions} lists the ten operating points of the direction study. The random direction has the same norm as the prefix correction at every hand-over; the reversed direction negates it. \Cref{supp:fig:directions} plots the same points.

\begin{table}[!htb]
\centering\footnotesize\setlength{\tabcolsep}{3pt}
\caption{Correction directions. Success (\%). Sync.: synchronous success at the same window end, measured in the same study. $^\dagger$Evaluated in a separate run.}
\label{supp:tab:directions}
\begin{tabular}{@{}lcccccc@{}}
\toprule
Policy & $(d,E)$ & Sync. & Async. & +corr. & Random & Reversed \\
\midrule
X-WAM & (12, 20) & 73.8 & 60.8 & \textbf{75.0} & 56.3 & 45.0 \\
GR00T N1.5 & (7, 9) & 75.3 & 60.0 & \textbf{75.0} & 47.7 & 28.7 \\
GR00T N1.5 & (5, 11) & 75.3 & 60.7 & \textbf{75.3} & 63.0 & 43.3 \\
GR00T N1.5$^\dagger$ & (8, 8) & 75.3 & 54.0 & \textbf{71.0} & 41.5 & 7.0 \\
GR00T N1.5$^\dagger$ & (6, 10) & 75.3 & 57.0 & \textbf{72.5} & 61.0 & 31.5 \\
Cosmos Policy$^\dagger$ & (8, 8) & 94.0 & 86.0 & \textbf{96.5} & 74.0 & 34.0 \\
SmolVLA & (10, 15) & 33.3 & 26.0 & \textbf{37.7} & 24.0 & 14.0 \\
ACT & (8, 16) & 44.0 & 27.0 & \textbf{50.0} & 37.5 & 17.5 \\
ACT$^\dagger$ & (8, 8) & 61.0 & 53.5 & \textbf{69.0} & 40.5 & 16.0 \\
ACT$^\dagger$ & (12, 12) & 58.5 & 30.5 & \textbf{51.0} & 23.0 & 1.5 \\
 
\bottomrule
\end{tabular}
\end{table}

\subsection{Delay jitter}
\label{supp:jitter}

GR00T N1.5 is evaluated at $E=8$ with the delay of each request drawn uniformly from $\{4,\ldots,8\}$ steps; the three arms share the same delay sequence, and the correction uses the realized delay of each request (\cref{supp:tab:jitter}).

\begin{table}[!htb]
\centering\footnotesize\setlength{\tabcolsep}{4pt}
\caption{GR00T N1.5 on LIBERO-10 with delay jitter, $E=8$, 300 episodes per arm.}
\label{supp:tab:jitter}
\begin{tabular}{@{}lcc@{}}
\toprule
Arm & Success (\%) & Diff.\ vs.\ async.\ (pp) \\
\midrule
Asynchronous & 61.0 & -- \\
Chunk averaging (every 8 steps) & 60.3 & $-0.7$ [$-5.3$, 4.7] \\
+ correction (ours) & \textbf{77.3} & $+16.3$ [9.7, 23.3] \\
\bottomrule
\end{tabular}
\end{table}

\subsection{Combination with other methods}
\label{supp:stacking}

\Cref{supp:tab:stacking} applies prefix correction to ACT alone and on top of TE and reproductions of VLASH and A2C2. The VLASH reproduction fine-tunes ACT with state offsets for delays 0--8; the A2C2 reproduction adds a per-step residual head. Each row compares the same method with and without correction at the same execution length.

\begin{table}[!htb]
\centering\footnotesize\setlength{\tabcolsep}{2.8pt}
\caption{Prefix correction combined with other methods on ACT. Success (\%) without and with correction, paired difference (pp) and 95\% interval.}
\label{supp:tab:stacking}
\begin{tabular}{@{}llccccc@{}}
\toprule
Method & Delay & $E$ & w/o & with & Diff. & 95\% CI \\
\midrule
ACT & $d\le8$ & 16 & 47.4 & 53.8 & +6.4 & [2.6, 10.5] \\
ACT & $d=12$ & 12 & 24.7 & 45.3 & +20.7 & [13.3, 28.7] \\
ACT & $d=16$ & 16 & 8.0 & 29.3 & +21.3 & [10.0, 33.7] \\
ACT + TE & $d\le8$ & 1 & 32.2 & 37.3 & +5.1 & [1.6, 8.9] \\
ACT + TE & $d=12$ & 1 & 17.3 & 32.3 & +15.0 & [6.3, 24.7] \\
ACT + TE & $d=16$ & 1 & 15.3 & 27.3 & +12.0 & [3.3, 22.3] \\
ACT + VLASH & $d\le8$ & 16 & 58.6 & 63.5 & +4.9 & [1.8, 8.7] \\
ACT + VLASH & $d=12$ & 12 & 31.3 & 40.7 & +9.3 & [0.0, 19.7] \\
ACT + VLASH & $d=16$ & 16 & 19.7 & 19.0 & -0.7 & [-7.7, 6.0] \\
ACT + A2C2 & $d\le8$ & 16 & 53.7 & 60.2 & +6.5 & [4.3, 8.8] \\
ACT + A2C2 & $d=12$ & 12 & 46.3 & 61.7 & +15.3 & [9.0, 22.0] \\
ACT + A2C2 & $d=16$ & 16 & 33.7 & 46.3 & +12.7 & [0.3, 27.3] \\
 
\bottomrule
\end{tabular}
\end{table}

\subsection{Hand-over treatments}
\label{supp:handover-treatments}

\Cref{supp:tab:handover} extends Table~2(c) with GR00T N1.5 at $(d,E)=(5,11)$ and X-WAM at $(12,20)$. For the future-state input, a shadow environment replays the commands to be executed during inference, and its robot state at the arrival step replaces the robot-state input of the request; the image input and the checkpoint are unchanged.

\begin{table}[!htb]
\centering\footnotesize\setlength{\tabcolsep}{2.6pt}
\caption{Hand-over treatments. Success (\%). The synchronous reference is measured in the same study. Pinned prefix (GR00T N1.5): 4-step linear transition from the previous chunk to the new chunk.}
\label{supp:tab:handover}
\begin{tabular}{@{}lcccc@{}}
\toprule
 & \multicolumn{2}{c}{GR00T N1.5} & ACT & X-WAM \\
\cmidrule(lr){2-3}\cmidrule(lr){4-4}\cmidrule(lr){5-5}
$(d,E)$ & (7, 9) & (5, 11) & (8, 16) & (12, 20) \\
\midrule
Synchronous, same $n$ & 75.3 & 75.3 & 44.0 & 73.8 \\
Asynchronous & 60.0 & 60.7 & 27.0 & 60.8 \\
+ correction (ours) & \textbf{75.0} & \textbf{75.3} & \textbf{50.0} & \textbf{75.0} \\
RTC & 59.7 & -- & n/a & 63.8 \\
Pinned prefix / blending & 49.3 & 54.7 & 27.5 & -- \\
Future-state input & 13.3 & -- & 4.5 & -- \\
\midrule
Episodes & 300 & 300 & 200 & 240 \\
\bottomrule
\end{tabular}
\end{table}

\begin{figure}[!htb]
\centering
\includegraphics[width=\linewidth]{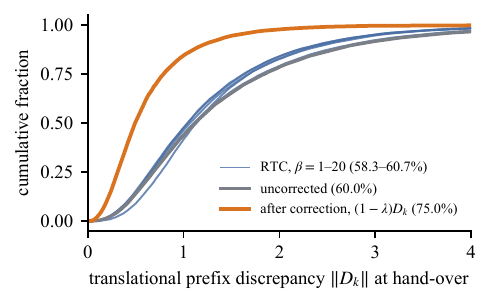}
\caption{Prefix discrepancy at hand-over, GR00T N1.5 at $(d,E)=(7,9)$, 300 episodes per arm. Success in parentheses.}
\label{supp:fig:dk}
\end{figure}

At $(d,E)=(7,9)$ on GR00T N1.5, across the RTC variants we evaluated (guidance caps $\beta$ from 1 to 20, 300 episodes each), the median translational prefix discrepancy at hand-over is 0.93--1.01 times that without correction and success is 58.3--60.7\%; after prefix correction, the residual $(1-\lambda)D_k$ is 0.44 times that without correction and success is 75.0\%. \Cref{supp:fig:dk} shows the full distributions.

\paragraph{RTC at the execution lengths of FIT.}
\Cref{supp:tab:rtcfit} runs RTC with the execution lengths of FIT in Table~1 on the four LIBERO-10 policies, with all other settings as in Table~1. RTC then stays within 1.3 points of ``Select $E$ only'' on every policy and is below FIT on GR00T N1.5 and Cosmos Policy, with intervals excluding zero.

\begin{table*}[!tb]
\centering\footnotesize\setlength{\tabcolsep}{4pt}
\caption{RTC at the execution lengths of FIT on LIBERO-10. Success (\%) and equivalent calls per episode, averaged over delays; RTC minus FIT (pp) with 95\% interval. Episodes per method.}
\label{supp:tab:rtcfit}
\begin{tabular}{@{}lcccccccc@{}}
\toprule
 & \multicolumn{2}{c}{RTC, FIT's $E$} & \multicolumn{2}{c}{Select $E$ only} & \multicolumn{2}{c}{FIT} & & \\
\cmidrule(lr){2-3}\cmidrule(lr){4-5}\cmidrule(lr){6-7}
Policy & Succ. & Comp. & Succ. & Comp. & Succ. & Comp. & RTC minus FIT & Ep. \\
\midrule
GR00T N1.5 & 66.2 & 54.1 & 64.9 & 32.8 & \textbf{72.8} & 30.5 & $-6.6$ $[-9.9,-3.3]$ & 1500 \\
$\pi_{0.5}$ & 92.8 & 72.1 & 92.7 & 35.8 & 92.8 & 35.5 & $0.0$ $[-2.0,2.3]$ & 600 \\
SmolVLA & 28.7 & 64.5 & 28.1 & 22.6 & \textbf{30.9} & 21.7 & $-2.2$ $[-6.6,2.1]$ & 1800 \\
Cosmos Policy & 91.9 & 135.7 & 92.2 & 26.2 & \textbf{97.2} & 24.7 & $-5.3$ $[-8.6,-2.6]$ & 900 \\
\bottomrule
\end{tabular}
\end{table*}

\subsection{Correction gain}
\label{supp:gain}

\begin{figure}[!htb]
\centering
\includegraphics[width=\linewidth]{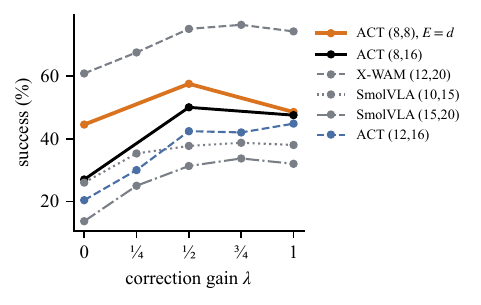}
\caption{Success by correction gain $\lambda$ (\cref{supp:tab:matched,supp:tab:gainsweep}).}
\label{supp:fig:gain}
\end{figure}

\Cref{supp:tab:matched} lists the matched whole-episode study on ACT at $d=8$ with 200 episodes per cell, and \cref{supp:tab:gainsweep} additional gain sweeps. \Cref{supp:fig:gain} plots both.

\begin{table*}[!tb]
\centering\footnotesize\setlength{\tabcolsep}{4pt}
\caption{Matched whole-episode gain study, ACT at $d=8$. Success (\%) by gain, paired differences (pp) with 95\% intervals, and the centered correlation between adjacent XYZ prefix discrepancies.}
\label{supp:tab:matched}
\begin{tabular}{@{}lccccccc@{}}
\toprule
$(d,E)$ & $\lambda=0$ & $\lambda=\tfrac12$ & $\lambda=1$ & $\tfrac12$ minus 0 & 1 minus $\tfrac12$ & Corr.\ ($\tfrac12$) & Corr.\ (1) \\
\midrule
(8, 8) & 44.5 & 57.5 & 48.5 & +13.0 [5.0, 23.0] & -9.0 [-18.0, 1.5] & -0.47 & -0.87 \\
(8, 16) & 27.0 & 50.0 & 47.5 & +23.0 [13.0, 34.0] & -2.5 [-10.0, 6.0] & +0.18 & +0.03 \\
 
\bottomrule
\end{tabular}
\end{table*}

\begin{table}[!htb]
\centering\footnotesize\setlength{\tabcolsep}{3pt}
\caption{Additional gain sweeps. Success (\%) by gain $\lambda$.}
\label{supp:tab:gainsweep}
\begin{tabular}{@{}lcccccccc@{}}
\toprule
Policy & $(d,E)$ & $E-d$ & 0 & 0.25 & 0.5 & 0.75 & 1 & Episodes \\
\midrule
X-WAM & (12, 20) & 8 & 60.8 & 67.5 & 75.0 & 76.3 & 74.2 & 240 \\
SmolVLA & (10, 15) & 5 & 26.0 & 35.3 & 37.7 & 38.7 & 38.0 & 300 \\
SmolVLA & (15, 20) & 5 & 13.7 & 25.0 & 31.3 & 33.7 & 32.0 & 300 \\
ACT & (12, 16) & 4 & 20.4 & 30.0 & 42.4 & 42.0 & 44.8 & 500 \\
 
\bottomrule
\end{tabular}
\end{table}

\subsection{Scene perturbations}
\label{supp:scene}

\begin{figure}[!htb]
\centering
\includegraphics[width=\linewidth]{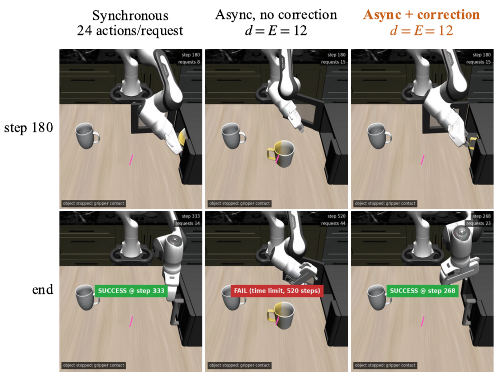}
\caption{ACT on LIBERO-10 with the target mug moving at 2\,cm/s, one episode from the same initial state under each method. Top: step 180; bottom: end of the episode.}
\label{supp:fig:motion}
\end{figure}

\paragraph{Controlled object motion.}
Table~3(a) uses ACT at $d=E=12$ on LIBERO-10 with 200 episodes per cell. The target object moves horizontally at a prescribed speed of 0, 2, or 5\,cm/s and stops at gripper contact, after a 15\,mm lift, or at the workspace boundary. The synchronous reference executes 24 actions per request. \Cref{supp:fig:motion} shows one episode.

\begin{figure*}[!tb]
\centering
\includegraphics[width=\linewidth]{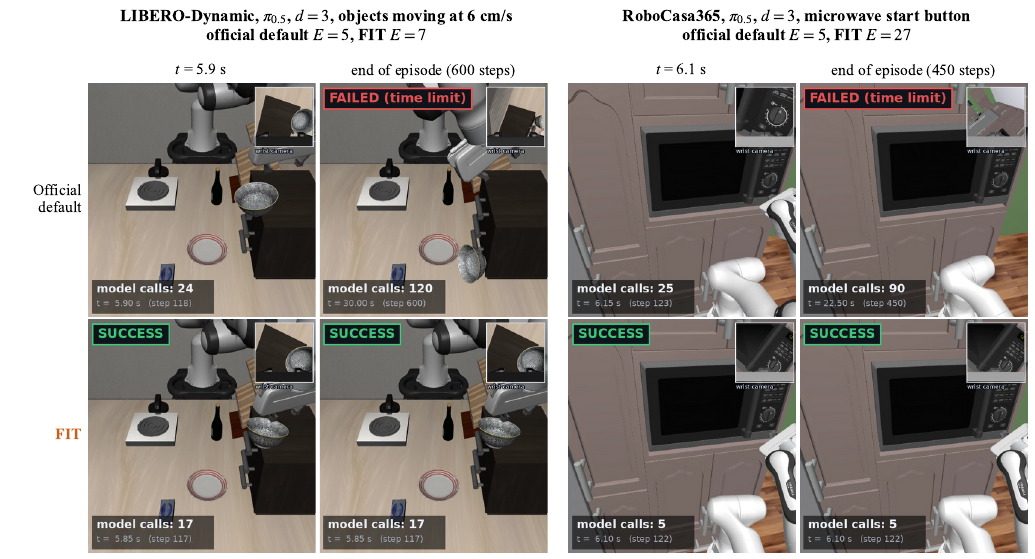}
\caption{Example episodes of $\pi_{0.5}$ at $d=3$ on LIBERO-Dynamic (left) and RoboCasa365 (right), with the same task, initial state, and seed for both methods. Overlays give the model calls and the elapsed time; after success the final frame is held.}
\label{supp:fig:dynrc}
\end{figure*}

\paragraph{LIBERO-Dynamic.}
Objects move continuously at 0.06\,m/s. \Cref{supp:tab:dynamic} adds Cosmos Policy to Table~3(b). ACT, GR00T N1.5, and SmolVLA reach at most 4.0\%, 7.0\%, and 1.7\% synchronous success and are not listed. \Cref{supp:fig:dynrc} shows example episodes on LIBERO-Dynamic and RoboCasa365.

\begin{table}[!htb]
\centering\footnotesize\setlength{\tabcolsep}{2.5pt}
\caption{LIBERO-Dynamic. Success (\%), equivalent calls per episode, episodes per method, and paired difference from the official default (pp, 95\% interval). $E$ listed per delay.}
\label{supp:tab:dynamic}
\resizebox{\linewidth}{!}{\begin{tabular}{@{}llccccc@{}}
\toprule
Policy & Method & $E$ & Succ. & Comp. & Ep. & Diff. \\
\midrule
$\pi_{0.5}$ & Official default & 5 & 50.8 & 80.6 & 1200 & -- \\
$\pi_{0.5}$ & FIT & 4/3/2/7/6/5 & 56.6 & 99.4 & 1200 & +5.8 [2.5, 9.0] \\
$\pi_{0.5}$ & TE & 1 & 48.6 & 415.6 & 1200 & -2.2 [-5.4, 1.1] \\
$\pi_{0.5}$ & RTC & $\max(1,d)$ & 52.5 & 495.4 & 1200 & +1.8 [-1.2, 4.7] \\
Cosmos Policy & Official default & 15/13/11 & 8.7 & 45.6 & 300 & -- \\
Cosmos Policy & FIT & 11/9/7 & 17.3 & 64.8 & 300 & +8.7 [2.0, 16.0] \\
Cosmos Policy & TE & 1 & 9.3 & 575.7 & 300 & +0.7 [-4.0, 5.0] \\
 
\bottomrule
\end{tabular}}
\end{table}

\subsection{RoboCasa365}
\label{supp:rc365}

\Cref{supp:tab:rc365} lists the official default, TE, and FIT on the 18 Atomic-Seen tasks, and \cref{supp:tab:rc365tasks} the per-task success. Delays are $d=0,1,3,5$ with 180 episodes per delay and method. \Cref{supp:fig:dynrc} (right) shows an example episode.

\begin{table}[!htb]
\centering\footnotesize\setlength{\tabcolsep}{2.5pt}
\caption{RoboCasa365. Success (\%), equivalent calls per episode, episodes per method, and paired difference from the official default (pp, 95\% interval). $E$ listed for $d=0/1/3/5$.}
\label{supp:tab:rc365}
\resizebox{\linewidth}{!}{\begin{tabular}{@{}llccccc@{}}
\toprule
Policy & Method & $E$ & Succ. & Comp. & Ep. & Diff. \\
\midrule
$\pi_{0.5}$ & Official default & 5/5/5/5 & 52.5 & 98.1 & 720 & -- \\
$\pi_{0.5}$ & FIT & 30/29/27/25 & 58.8 & 16.4 & 720 & +6.3 [0.6, 12.1] \\
$\pi_{0.5}$ & TE & 1/1/1/1 & 52.4 & 450.7 & 720 & -0.1 [-8.8, 7.6] \\
GR00T N1.5 & Official default & 16/15/13/11 & 50.3 & 35.0 & 720 & -- \\
GR00T N1.5 & FIT & 16/15/13/11 & 50.0 & 35.2 & 720 & -0.3 [-3.1, 2.5] \\
GR00T N1.5 & TE & 1/1/1/1 & 48.9 & 459.1 & 720 & -1.4 [-7.5, 4.4] \\
 
\bottomrule
\end{tabular}}
\end{table}

\begin{table}[!htb]
\centering\footnotesize\setlength{\tabcolsep}{2.5pt}
\caption{RoboCasa365 per-task success (\%), averaged over delays, 40 episodes per task and method.}
\label{supp:tab:rc365tasks}
\begin{tabular}{@{}lcccccc@{}}
\toprule
 & \multicolumn{3}{c}{$\pi_{0.5}$} & \multicolumn{3}{c}{GR00T N1.5} \\
\cmidrule(lr){2-4}\cmidrule(lr){5-7}
Task & Default & TE & FIT & Default & TE & FIT \\
\midrule
CloseBlenderLid & 2.5 & 10.0 & 15.0 & 7.5 & 0.0 & 12.5 \\
CloseFridge & 62.5 & 80.0 & 87.5 & 72.5 & 67.5 & 77.5 \\
CloseToasterOvenDoor & 40.0 & 70.0 & 50.0 & 50.0 & 55.0 & 52.5 \\
CoffeeSetupMug & 32.5 & 37.5 & 52.5 & 27.5 & 0.0 & 25.0 \\
NavigateKitchen & 7.5 & 12.5 & 10.0 & 12.5 & 10.0 & 10.0 \\
OpenCabinet & 60.0 & 65.0 & 72.5 & 77.5 & 77.5 & 72.5 \\
OpenDrawer & 42.5 & 60.0 & 55.0 & 67.5 & 65.0 & 57.5 \\
OpenStandMixerHead & 87.5 & 100.0 & 82.5 & 80.0 & 90.0 & 82.5 \\
PickPlaceCounterToCabinet & 75.0 & 65.0 & 70.0 & 62.5 & 67.5 & 75.0 \\
PickPlaceCounterToStove & 70.0 & 47.5 & 65.0 & 45.0 & 52.5 & 47.5 \\
PickPlaceDrawerToCounter & 70.0 & 50.0 & 62.5 & 57.5 & 50.0 & 50.0 \\
PickPlaceSinkToCounter & 95.0 & 90.0 & 92.5 & 72.5 & 90.0 & 80.0 \\
PickPlaceToasterToCounter & 55.0 & 77.5 & 70.0 & 72.5 & 67.5 & 72.5 \\
SlideDishwasherRack & 85.0 & 90.0 & 90.0 & 62.5 & 62.5 & 62.5 \\
TurnOffStove & 2.5 & 2.5 & 32.5 & 15.0 & 7.5 & 12.5 \\
TurnOnElectricKettle & 37.5 & 15.0 & 55.0 & 37.5 & 37.5 & 37.5 \\
TurnOnMicrowave & 50.0 & 10.0 & 35.0 & 32.5 & 2.5 & 32.5 \\
TurnOnSinkFaucet & 70.0 & 60.0 & 60.0 & 52.5 & 77.5 & 40.0 \\
 
\bottomrule
\end{tabular}
\end{table}

\subsection{Shared-GPU serving}
\label{supp:serving}

\paragraph{Stacks.}
The original stack runs X-WAM with 50 video and 10 action denoising steps, chunk length 32, batch size 1, in bfloat16. The accelerated stack replaces the action denoiser with a one-step distilled student, uses FP8 weights and a distilled small VAE encoder, fused kernels, cached text context, and one captured CUDA graph per robot, and does not generate the full video. Under synchronous execution with 32 actions per request on 480 paired episodes of the 24 RoboCasa tasks, its success is 79.0\% against 78.3\% for the original stack. The synchronous curves of the two stacks, measured with 240 episodes per point, give $n^\dagger=28$ and $32$.

\paragraph{Request time.}
Request time is the wall-clock round trip of one inference call, excluding rendering, physics, and resets. The median is 0.53\,s for the original stack and 36--61\,ms for the accelerated stack (\cref{supp:tab:robots}).

\begin{figure}[!htb]
\centering
\includegraphics[width=\linewidth]{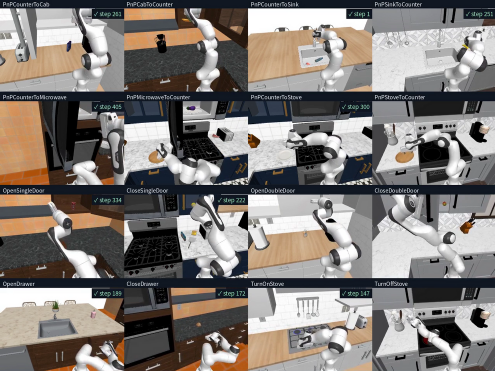}
\caption{One frame of 16 RoboCasa tasks served by one GPU with the accelerated stack (\cref{supp:tab:robots}). \checkmark: task completed, with the step of completion.}
\label{supp:fig:robots16}
\end{figure}

\paragraph{Simulation.}
All robots run on a common 20\,Hz control clock. A single inference process serves requests one at a time in arrival order with batch size 1; a request starts at the later of its issue time and the completion of the previous request, and its chunk becomes available at the first control step after completion, so the delay includes queueing. Robot $r$ issues its requests with phase $\lfloor rE/R\rfloor$. A new chunk is executed from index $d$; FIT applies prefix correction with $\lambda=\tfrac12$, and the official default uses $E=16$ without correction. If a robot has executed its chunk to the end before the next chunk arrives, it waits in place for one step (zero arm increment, gripper held); these are the waiting steps. If a request is due while the robot's previous request has not returned, it is skipped. The first chunk of each episode is generated synchronously. Successful tasks per GPU-hour are $3600\,R$ times the number of successes divided by the total episode time. \Cref{supp:fig:robots16} shows one frame with $R=16$.

\begin{table*}[!tb]
\centering\footnotesize\setlength{\tabcolsep}{3.5pt}
\caption{Shared-GPU configurations in Fig.~5. $d$: median request time in control steps of 50\,ms. No queue: \checkmark\ if $Rd\le E$ and $d+E\le H$ ($H=32$).}
\label{supp:tab:robots}
\begin{tabular}{@{}lcccccccccccc@{}}
\toprule
Stack & $R$ & Method & $E$ & $d$ & No queue & Episodes & Success (\%) & Waiting steps & Skipped requests & Request (ms) & Tasks / GPU-hour \\
\midrule
Original & 1 & Official default & 16 & 11 & \checkmark & 240 & 66.7 & 0 & 0 & 538 & 128.2 \\
Original & 1 & FIT & 16 & 11 & \checkmark & 240 & 73.3 & 0 & 0 & 538 & 148.5 \\
Original & 2 & Official default & 16 & 11 & $\times$ & 240 & 29.6 & 33465 & 2257 & 535 & 85.6 \\
Original & 2 & FIT & 22 & 11 & $\times$ & 120 & 68.3 & 2479 & 0 & 540 & 258.3 \\
Original & 3 & Official default & 16 & 11 & $\times$ & 240 & 3.8 & 95166 & 4028 & 531 & 14.3 \\
Original & 3 & FIT & 20 & 11 & $\times$ & 240 & 27.5 & 79194 & 2245 & 531 & 111.7 \\
Accelerated & 1 & Official default & 16 & 1 & \checkmark & 120 & 61.7 & 0 & 0 & 38 & 113.3 \\
Accelerated & 1 & FIT & 31 & 1 & \checkmark & 120 & 79.2 & 3 & 0 & 36 & 165.4 \\
Accelerated & 4 & Official default & 16 & 1 & \checkmark & 120 & 61.7 & 0 & 0 & 48 & 450.7 \\
Accelerated & 4 & FIT & 31 & 1 & \checkmark & 120 & 80.8 & 149 & 0 & 44 & 686.7 \\
Accelerated & 8 & Official default & 16 & 2 & \checkmark & 120 & 65.0 & 0 & 0 & 61 & 986.2 \\
Accelerated & 8 & FIT & 30 & 1 & \checkmark & 120 & 75.8 & 0 & 0 & 49 & 1243.4 \\
Accelerated & 16 & Official default & 16 & 2 & $\times$ & 120 & 56.7 & 5008 & 499 & 56 & 1585.7 \\
Accelerated & 16 & FIT & 30 & 1 & \checkmark & 120 & 75.0 & 3 & 0 & 49 & 2444.2 \\
 
\bottomrule
\end{tabular}
\end{table*}

\subsection{Real-robot evaluation}
\label{supp:real}

\begin{figure*}[!tb]
\centering
\includegraphics[width=\linewidth]{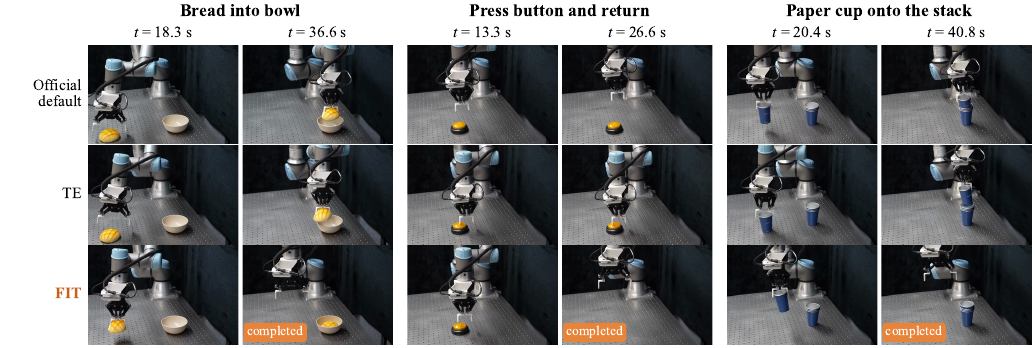}
\caption{One real-robot trial per method and task (ACT, $d=8$), shown at the same elapsed time $t$: half of the FIT trial's duration, and its end.}
\label{supp:fig:real}
\end{figure*}

ACT runs on a UR7e arm with a DH AG95 gripper at 20\,Hz and outputs incremental end-effector pose commands; it is trained on teleoperated demonstrations, 100 per task. The inference delay of $d=8$ steps is injected: each chunk becomes available 8 control steps after its request. FIT applies prefix correction with $\lambda=\tfrac12$. The official default uses $E=24$; FIT uses $E=16$, selected from ACT's synchronous curve in simulation. A bread trial succeeds when the bread is in the bowl. A button trial succeeds when the button is pressed and the arm returns to the start. The coaster in the cup task holds a stack of paper cups: the cup is placed onto the stack, which requires aligning it with the rim, and a trial succeeds when it is nested on the stack. Each method is evaluated for 30 trials per task, alternating between methods. Task time is the wall-clock time to success, with timeouts counted as 60\,s, averaged over all 30 trials. \Cref{supp:fig:real} shows one trial per method and task.

\section{Derivations}
\label{supp:theory}

Throughout this section, positions and increments are the arm-pose components selected by $M$, expressed in common additive coordinates; $x_t$ is the arm pose at control step $t$, and $u_t$ is the increment issued at step $t$, including any earlier correction.

\subsection{Prefix discrepancy and persistent offset}
\label{supp:offset}
\begin{figure}[!htb]
\centering
\includegraphics[width=\linewidth]{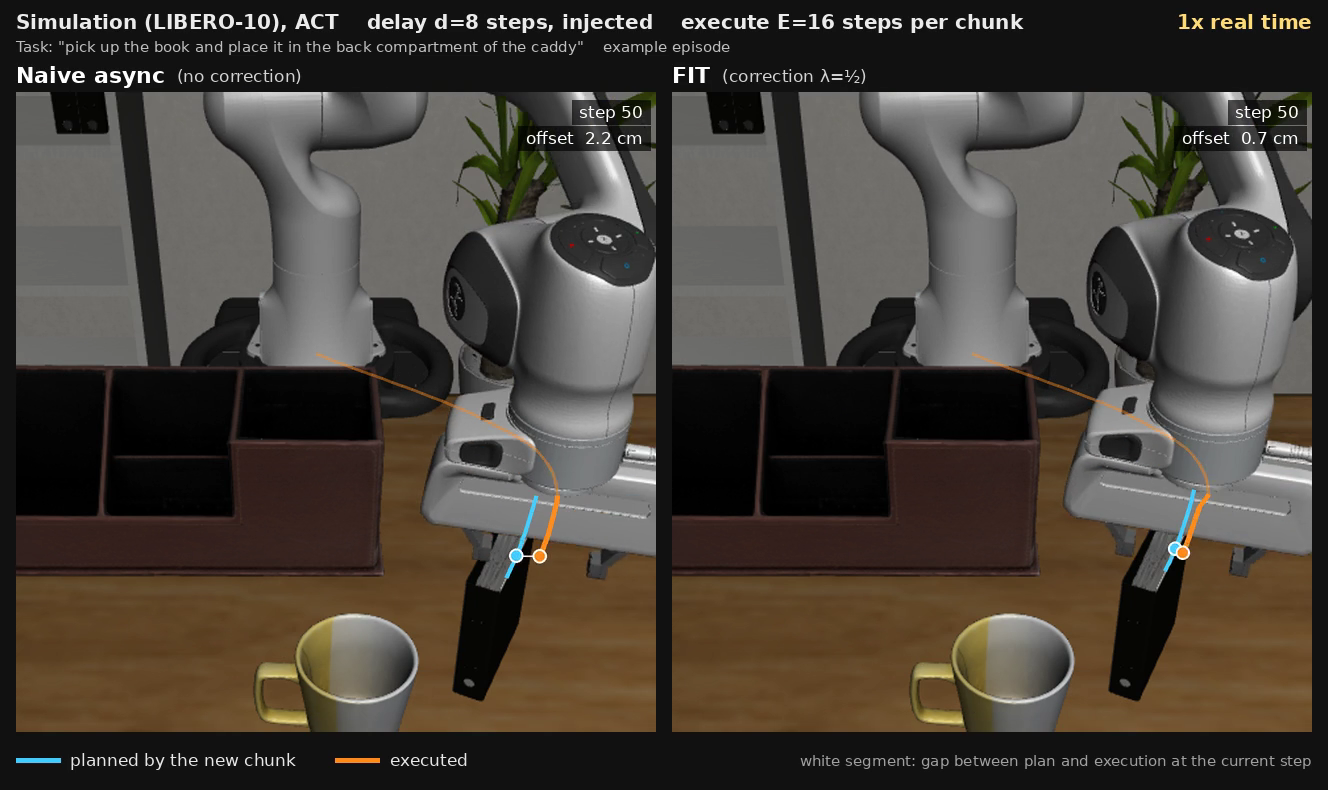}
\caption{ACT on LIBERO-10 at $d=8$, $E=16$, step 50 of an example episode. Blue: end-effector path planned by the newly arrived chunk, replayed from the state at its observation; orange: executed path. Left: without correction (offset 2.2\,cm); right: with prefix correction (0.7\,cm).}
\label{supp:fig:frame}
\end{figure}

Consider request $k$, issued at $s=s_k$ from observation $o_s$, which returns the chunk $\hat a_{0:H}$. Its integrated reference path starts from the pose at the observation,
\begin{equation}
\hat x_{s+j}=x_s+\sum_{i<j}\hat a_i,\qquad j=0,\ldots,H .
\end{equation}
During inference the robot executes the increments $u_s,\ldots,u_{s+d-1}$, so under additive motion $x_{t+1}=x_t+u_t$,
\begin{equation}
x_{s+d}=x_s+\sum_{i<d}u_{s+i},\qquad
\hat x_{s+d}-x_{s+d}=\sum_{i<d}(\hat a_i-u_{s+i})=D_k .
\end{equation}
Executing the suffix $\hat a_d,\ldots,\hat a_{d+E-1}$ without correction gives, for $m=0,\ldots,E$,
\begin{equation}
x_{s+d+m}=x_{s+d}+\sum_{i=d}^{d+m-1}\hat a_i=\hat x_{s+d+m}-D_k ,
\end{equation}
which is Eq.~(2). \Cref{supp:fig:frame} shows one hand-over in simulation.

\subsection{Local residual, end pose, and action age}
\label{supp:residual}
Prefix correction adds $\lambda D_k$ to the first executed increment. With exact additive execution and an unclipped correction, the added term enters every later cumulative sum, so for $m=1,\ldots,E$
\begin{equation}
x^{\mathrm c}_{s+d+m}=x_{s+d+m}+\lambda D_k=\hat x_{s+d+m}-(1-\lambda)D_k ,
\end{equation}
which is Eq.~(4). For $\lambda=1$ and $m=E$, $x^{\mathrm c}_{s+d+E}=\hat x_{s+d+E}$: the pose at the window end equals the pose reached by synchronously executing the first $d+E$ actions of the chunk from $x_s$.

The executed action $\hat a_i$, $i\in[d,d+E)$, runs at step $s+i$, i.e.\ $i$ steps after its observation. Synchronous execution with $n=d+E$ executes indices $[0,n)$, so the oldest executed action has the same age $d+E-1$ in both cases. The correction changes neither the request times nor these indices.

\subsection{Repeated hand-overs and half gain}
\label{supp:handover}
Let $\varphi\in[0,1]$ be the fraction of the correction applied at arrival $k$ that is executed after request $k+1$ is issued. If $E>d$ and the correction is not clipped, it is executed at step $s_k+d<s_{k+1}$ and is reflected in the observation $o_{s_{k+1}}$, so $\varphi=0$. If $E=d$, request $k+1$ is issued at the arrival step $s_k+d$ before the correction is executed, so $\varphi=1$. Clipping with carry-over (\cref{supp:executor}) spreads the correction over several steps and gives intermediate $\varphi$.

The executed part $\lambda\varphi D_k$ is a command issued during the inference of request $k+1$ that its chunk does not anticipate. Writing $r_{k+1}$ for the prefix discrepancy of request $k+1$ computed without this part and substituting into the definition of $D_{k+1}$ gives
\begin{equation}
D_{k+1}=r_{k+1}-\lambda\varphi D_k ,
\label{supp:eq:recursion}
\end{equation}
which is Eq.~(5). Unrolling from $D_0$,
\begin{equation}
D_k=(-\lambda\varphi)^k D_0+\sum_{j=1}^{k}(-\lambda\varphi)^{k-j}r_j .
\end{equation}
For $q=\lambda\varphi<1$ and $\sup_j\|r_j\|\le\bar r$, the initial term decays and
\begin{equation}
\limsup_{k\to\infty}\|D_k\|\le\frac{\bar r}{1-q},
\end{equation}
with equality approached by the alternating input $r_j=(-1)^j\bar r$. The applied correction $\lambda D_k$ is therefore bounded by $\lambda/(1-\lambda\varphi)$ times the largest discrepancy without feedback. Over $\varphi\in[0,1]$ this factor is largest at $\varphi=1$, where it equals $\lambda/(1-\lambda)$; it is at most one for every $\varphi$ if and only if $\lambda\le\tfrac12$. For a given discrepancy $D_k$, the local residual $(1-\lambda)D_k$ decreases with $\lambda$, so $\lambda=\tfrac12$ is the gain with the smallest local residual under this constraint. For $\lambda=\varphi=1$ the recursion has its pole on the unit circle, and successive corrections alternate in sign without decay.

\subsection{Absolute-target and force-control interfaces}
\label{supp:interfaces}
Some deployment interfaces integrate each chunk into absolute targets anchored at the pose of its source observation, $g_{s+j}=x_s+\sum_{i<j}\hat a_i=\hat x_{s+j}$. Executing these targets from index $d$ with exact tracking in the same coordinates gives $x_{s+d+m}=\hat x_{s+d+m}$, the local position of full correction ($\lambda=1$). Such interfaces therefore act as full-gain correction. At $E=d$, where $\varphi=1$ (\cref{supp:handover}), this is the case $\lambda\varphi=1$, in which successive corrections alternate in sign without decay. Across all 14 cells with $E=d$ in our gain studies (four policies), full gain has lower success than half gain in every cell (mean $-8.6$ percentage points; 5 cells with 95\% intervals below zero). On these interfaces, FIT's correction is obtained by shifting the targets by $-\tfrac12 D_k$, which gives the local position of half gain, and execution-length selection applies unchanged. For force-control interfaces, the commanded quantity is not an additive pose increment, so Eq.~(1) does not define the discrepancy; a correction operator for these interfaces must map the prefix discrepancy into the commanded force or impedance quantity.

\subsection{Proof of Proposition~1}
\label{supp:proof}
Fix $d$ and write $\sigma^\star=\sigma(n^\star(d))$. By assumption, for every $E\in\mathcal F(d)$,
\begin{equation}
\bigl|A(d,E)-\hat S(d+E)-b(d)\bigr|\le\eta .
\label{supp:eq:assumption}
\end{equation}
Let $E^\star\in\arg\max_{E\in\mathcal F(d)}A(d,E)$ and $E_n=n^\star(d)-d$.

\emph{Success bound.} By the selection rule, $\hat S(d+E_{\mathrm{FIT}})\ge\hat S(n^\star)-\sigma^\star$, and since $n^\star$ maximizes $\hat S$ over feasible window ends, $\hat S(n^\star)\ge\hat S(d+E^\star)$. Applying \cref{supp:eq:assumption} twice,
\begin{equation}
\begin{aligned}
A(d,E_{\mathrm{FIT}})
&\ge\hat S(d+E_{\mathrm{FIT}})+b(d)-\eta\\
&\ge\hat S(d+E^\star)+b(d)-\sigma^\star-\eta\\
&\ge A(d,E^\star)-\sigma^\star-2\eta .
\end{aligned}
\end{equation}

\emph{Call rate.} Let $E\in\mathcal F(d)$ satisfy $A(d,E)\ge A(d,E^\star)-(\sigma^\star-2\eta)$. Since $A(d,E^\star)\ge A(d,E_n)\ge\hat S(n^\star)+b(d)-\eta$,
\begin{equation}
\begin{aligned}
\hat S(d+E)+b(d)
&\ge A(d,E)-\eta\\
&\ge A(d,E^\star)-\sigma^\star+\eta\\
&\ge\hat S(n^\star)+b(d)-\sigma^\star .
\end{aligned}
\end{equation}
Thus $E$ meets the threshold of the selection rule, and $E\le E_{\mathrm{FIT}}(d)$ because $E_{\mathrm{FIT}}(d)$ is the largest such length. The call rate $1/E_{\mathrm{FIT}}$ is therefore no larger than $1/E$. \hfill$\square$

\subsection{Execution length across delays and robots per GPU}
\label{supp:capacity}
Let $\hat n$ maximize $\hat S$ over tested window ends. A window end $n$ is reachable at delay $d$ if $E=n-d$ satisfies $d\le E$ and $n\le H$ and lies on the candidate grid. If $2d\le\hat n$, $\hat n\le H$, and $\hat n-d$ lies on the grid, then $\hat n$ is reachable, so $n^\star(d)=\hat n$, and the threshold $\hat S(\hat n)-\sigma(\hat n)$ does not depend on $d$. The longest tolerated window end $n^\dagger$ is then also independent of $d$ whenever it is reachable, and $E_{\mathrm{FIT}}(d)=n^\dagger-d$ up to the grid spacing.

Let $R$ robots share a GPU that serves one request at a time, each request taking $d$ control steps, with requests of different robots staggered within each period of $E$ steps. The GPU is busy for $Rd$ steps per period, so no request waits if and only if $Rd\le E$; every robot then observes delay $d$. Substituting $E=n^\dagger-d$ gives
\begin{equation}
R\le\frac{n^\dagger}{d}-1,
\qquad
d\le\frac{n^\dagger}{R+1},
\end{equation}
which is Eq.~(9).

\section{Synchronous curves and the window-end relation}
\label{supp:curves}

\paragraph{Synchronous curves.}
\Cref{supp:tab:curves} lists the measured synchronous success $\hat S(n)$. For GR00T N1.5 and SmolVLA on LIBERO-10, Fig.~2 uses the selection curves extended by 100 additional episodes at $n=8$ and $16$ (GR00T N1.5) and by an additional point at $n=24$ (SmolVLA). For ACT, the curve used in Fig.~2 and on the real robot was measured first; the selection curve was re-measured with the evaluation setup of Tables~1--3 (\cref{supp:actrefit}). A selection curve takes 350 to 2000 synchronous episodes and serves all delays; for comparison, Table~1 evaluates each method with 600 to 4320 episodes per policy (\cref{supp:tab:components}).

\begin{table*}[!tb]
\centering\footnotesize\setlength{\tabcolsep}{3pt}
\caption{Synchronous success $\hat S(n)$ (\%) by window end $n$. $N$: episodes per point (in parentheses where points differ).}
\label{supp:tab:curves}
\begin{tabular}{@{}llp{0.1\linewidth}cp{0.56\linewidth}@{}}
\toprule
Policy & Benchmark & Use & $N$ & $n$: $\hat S(n)$ \\
\midrule
X-WAM & RoboCasa & selection, Fig.~2 & 240 & 4: 55.0, 8: 59.6, 12: 60.0, 16: 66.3, 20: 70.8, 24: 75.8, 28: 76.7, 32: 73.8 \\
GR00T N1.5 & LIBERO-10 & selection & 100 & 1: 49.0, 2: 55.0, 4: 67.0, 6: 73.0, 8: 75.0, 10: 76.0, 12: 73.0, 14: 77.0, 16: 76.0 \\
GR00T N1.5 & LIBERO-10 & Fig.~2 & -- & 1: 49.0 (100), 2: 55.0 (100), 4: 67.0 (100), 6: 73.0 (100), 8: 75.5 (200), 10: 76.0 (100), 12: 73.0 (100), 14: 77.0 (100), 16: 73.5 (200) \\
$\pi_{0.5}$ & LIBERO-10 & selection, Fig.~2 & 50 & 2: 90.0, 3: 96.0, 4: 88.0, 6: 90.0, 7: 96.0, 8: 96.0, 10: 94.0 \\
SmolVLA & LIBERO-10 & selection & 50 & 2: 32.0, 3: 32.0, 5: 34.0, 8: 40.0, 10: 28.0, 15: 34.0, 20: 40.0, 25: 36.0, 30: 24.0, 40: 28.0, 50: 24.0 \\
SmolVLA & LIBERO-10 & Fig.~2 & -- & 2: 32.0 (50), 3: 32.0 (50), 5: 34.0 (50), 8: 40.0 (50), 10: 28.0 (50), 15: 34.0 (50), 20: 40.0 (50), 24: 27.0 (200), 25: 36.0 (50), 30: 24.0 (50), 40: 28.0 (50), 50: 24.0 (50) \\
ACT & LIBERO-10 & Fig.~2, real robot & 200 & 2: 44.0, 4: 59.5, 8: 63.0, 16: 61.0, 24: 58.5, 32: 47.5 \\
ACT & LIBERO-10 & selection & 200 & 2: 32.0, 4: 42.0, 8: 51.0, 12: 53.0, 16: 54.5, 20: 47.5, 24: 44.0, 28: 38.0, 32: 37.0 \\
GR00T N1.5 & RoboCasa365 & selection & 180 & 4: 34.4, 6: 38.3, 8: 40.6, 10: 43.9, 12: 46.7, 16: 52.8 \\
$\pi_{0.5}$ & RoboCasa365 & selection & 180 & 5: 44.4, 6: 44.4, 8: 52.2, 10: 50.6, 30: 56.7, 50: 48.9 \\
Cosmos Policy & LIBERO-Dynamic & selection & 100 & 4: 11.0, 6: 14.0, 8: 17.0, 10: 16.0, 12: 16.0, 16: 10.0 \\
$\pi_{0.5}$ & LIBERO-Dynamic & selection & 200 & 1: 47.5, 2: 49.5, 3: 59.0, 4: 61.0, 5: 57.5, 6: 54.5, 7: 55.5, 8: 57.5, 9: 52.0, 10: 56.0 \\
 
\bottomrule
\end{tabular}
\end{table*}

\begin{figure*}[!tb]
\centering
\includegraphics[width=\linewidth]{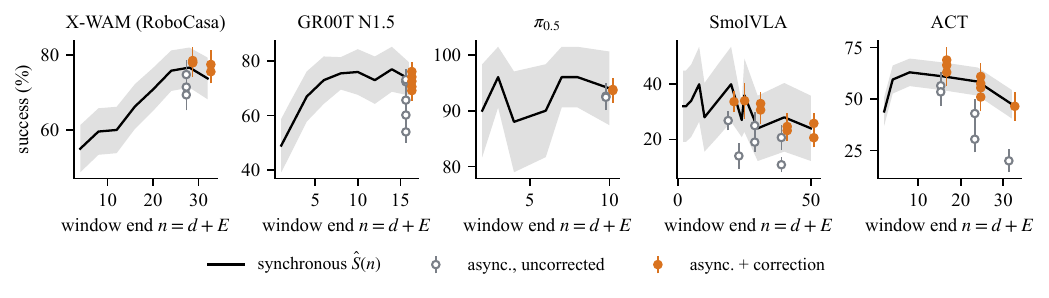}
\caption{Synchronous curves used in Fig.~2 (line; shaded: $\pm1.96$ standard errors) and the asynchronous cells of Fig.~2(a) at their window ends $n=d+E$ (bars: 95\% binomial intervals).}
\label{supp:fig:law}
\end{figure*}

\Cref{supp:fig:law} plots these curves with the asynchronous cells of Fig.~2(a) for X-WAM, GR00T N1.5, $\pi_{0.5}$, SmolVLA, and ACT.

\paragraph{Selection and evaluation episodes.}
For X-WAM, $\pi_{0.5}$, and SmolVLA, the selection curves use initial states disjoint from those of Table~1. For GR00T N1.5 and ACT, the selection curve shares its initial-state seeds with the first of the three evaluation seed groups. On the other two groups, whose initial states are sampled with disjoint seeds, FIT is 7.7 percentage points above the official default for GR00T N1.5 (95\% interval $[3.6,11.6]$) and 21.6 points for ACT ($[12.7,31.1]$), compared with 7.9 and 21.5 points on all three groups (\cref{supp:tab:xwampaired}).

\paragraph{Candidate grids.}
\Cref{supp:tab:grids} lists the candidate grid $\mathcal F(d)$ and the selected length at every evaluated delay. On LIBERO-10 and RoboCasa, $\hat S$ and $\sigma$ at untested window ends in the grid are linearly interpolated; on RoboCasa365 and LIBERO-Dynamic, the grid contains tested window ends only.

\begin{table*}[!tb]
\centering\footnotesize\setlength{\tabcolsep}{3pt}
\caption{Candidate grids $\mathcal F(d)$ and selected execution lengths $E_{\mathrm{FIT}}(d)$. ACT: lengths selected from its selection curve (\cref{supp:actrefit}).}
\label{supp:tab:grids}
\begin{tabular}{@{}llp{0.72\linewidth}@{}}
\toprule
Policy & Benchmark & $d$: $\mathcal F(d)\to E_{\mathrm{FIT}}(d)$ \\
\midrule
X-WAM & RoboCasa & $d{=}4$: \{4,8,12,16,20,24,28\} $\to$ 24; $d{=}8$: \{8,12,16,20,24\} $\to$ 20; $d{=}12$: \{12,16,20\} $\to$ 16 \\
GR00T N1.5 & LIBERO-10 & $d{=}1$: \{1,2,4,6,8,10,12,14,15\} $\to$ 15; $d{=}2$: \{2,4,6,8,10,12,14\} $\to$ 14; $d{=}4$: \{4,6,8,10,12\} $\to$ 12; $d{=}6$: \{6,8,10\} $\to$ 10; $d{=}8$: \{8\} $\to$ 8 \\
$\pi_{0.5}$ & LIBERO-10 & $d{=}1$: \{1,2,3,4,5,6,7,8,9\} $\to$ 9; $d{=}3$: \{3,4,5,6,7\} $\to$ 7 \\
SmolVLA & LIBERO-10 & $d{=}1$: \{1,2,3,5,10,20\} $\to$ 20; $d{=}3$: \{3,5,10,20,30\} $\to$ 20; $d{=}6$: \{6,10,15,20,30\} $\to$ 20; $d{=}10$: \{10,15,20,30,40\} $\to$ 15; $d{=}15$: \{15,20,30\} $\to$ 30; $d{=}20$: \{20,30\} $\to$ 30 \\
ACT & LIBERO-10 & $d{=}1$: \{2,4,8,12,16\} $\to$ 16; $d{=}2$: \{4,8,12,16\} $\to$ 16; $d{=}3$: \{4,8,12,16,20\} $\to$ 12; $d{=}4$: \{4,8,12,16,20\} $\to$ 12; $d{=}6$: \{6,8,10,12,16\} $\to$ 12; $d{=}8$: \{8,12,16,24\} $\to$ 8; $d{=}12$: \{12,16,20\} $\to$ 12 \\
GR00T N1.5 & RoboCasa365 & $d{=}0$: \{4,6,8,10,12,16\} $\to$ 16; $d{=}1$: \{3,5,7,9,11,15\} $\to$ 15; $d{=}3$: \{3,5,7,9,13\} $\to$ 13; $d{=}5$: \{5,7,11\} $\to$ 11 \\
$\pi_{0.5}$ & RoboCasa365 & $d{=}0$: \{5,6,8,10,30,50\} $\to$ 30; $d{=}1$: \{4,5,7,9,29,49\} $\to$ 29; $d{=}3$: \{3,5,7,27,47\} $\to$ 27; $d{=}5$: \{5,25,45\} $\to$ 25 \\
Cosmos Policy & LIBERO-Dynamic & $d{=}1$: \{3,5,7,9,11,15\} $\to$ 11; $d{=}3$: \{3,5,7,9,13\} $\to$ 9; $d{=}5$: \{5,7,11\} $\to$ 7 \\
$\pi_{0.5}$ & LIBERO-Dynamic & $d{=}0$: \{1,2,3,4,5,6,7,8,9,10\} $\to$ 4; $d{=}1$: \{1,2,3,4,5,6,7,8,9\} $\to$ 3; $d{=}2$: \{2,3,4,5,6,7,8\} $\to$ 2; $d{=}3$: \{3,4,5,6,7\} $\to$ 7; $d{=}4$: \{4,5,6\} $\to$ 6; $d{=}5$: \{5\} $\to$ 5 \\
 
\bottomrule
\end{tabular}
\end{table*}

\begin{figure}[!htb]
\centering
\includegraphics[width=0.75\linewidth]{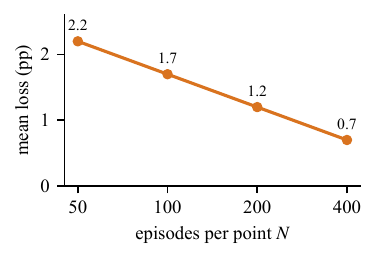}
\caption{Mean loss of the reselected window end over the 40 delays when every curve point is redrawn with $N$ episodes.}
\label{supp:fig:nscale}
\end{figure}

\paragraph{Sampling error of the synchronous curve.}
To measure how the sampling error of $\hat S$ affects the selected lengths, we redraw every point of each selection curve from a binomial distribution with its measured rate and episode count (2000 redraws), reselect $E$ by Eq.~(7) at every evaluated delay with the same candidate grid, and read the synchronous success of the reselected window end on the measured curve. \Cref{supp:tab:robust} lists the fraction of redraws that keep the original length and the mean loss relative to the best candidate window end, averaged over delays. Over all 40 delays, the mean loss is 1.5 percentage points. Treating the measured rates as true and redrawing every point with $N$ episodes, the mean loss over the 40 delays is 2.2, 1.7, 1.2, and 0.7 points for $N=50$, 100, 200, and 400 (\cref{supp:fig:nscale}).

\begin{table}[!htb]
\centering\footnotesize\setlength{\tabcolsep}{3pt}
\caption{Execution-length selection under redrawn synchronous curves (2000 redraws). Same $E$: fraction of redraws that keep the selected length (\%). Loss: synchronous success of the best candidate window end minus that of the reselected one (pp), averaged over delays.}
\label{supp:tab:robust}
\begin{tabular}{@{}llp{0.24\linewidth}cc@{}}
\toprule
Policy & Benchmark & Delays $d$ & Same $E$ & Loss \\
\midrule
X-WAM & RoboCasa & 4, 8, 12 & 52 & 1.1 \\
GR00T N1.5 & LIBERO-10 & 1, 2, 4, 6, 8 & 67 & 0.6 \\
$\pi_{0.5}$ & LIBERO-10 & 1, 3 & 27 & 0.7 \\
SmolVLA & LIBERO-10 & 1, 3, 6, 10, 15, 20 & 63 & 2.6 \\
ACT & LIBERO-10 & 1, 2, 3, 4, 6, 8, 12 & 61 & 1.7 \\
GR00T N1.5 & RoboCasa365 & 0, 1, 3, 5 & 96 & 0.2 \\
$\pi_{0.5}$ & RoboCasa365 & 0, 1, 3, 5 & 78 & 1.6 \\
Cosmos Policy & LIBERO-Dynamic & 1, 3, 5 & 55 & 1.2 \\
$\pi_{0.5}$ & LIBERO-Dynamic & 0--5 & 49 & 2.1 \\
\bottomrule
\end{tabular}
\end{table}

\paragraph{Prospective operating points.}
\Cref{supp:tab:prospective} lists the 20 operating points of Fig.~2(b). All were run after the corresponding synchronous curves were measured. Over these points, the root mean squared error is 4.0 percentage points for $S(d+E)$ and 8.8 for $S(E)$. Binomial sampling of the asynchronous runs and of the synchronous curves alone gives an expected root mean squared error of 5.3 percentage points at these points.

\begin{table}[!htb]
\centering\footnotesize\setlength{\tabcolsep}{3.5pt}
\caption{Operating points of Fig.~2(b). Success in \%.}
\label{supp:tab:prospective}
\begin{tabular}{@{}lcccccc@{}}
\toprule
Policy & $d$ & $E$ & $S(d{+}E)$ & $S(E)$ & Measured & Episodes \\
\midrule
ACT & 4 & 16 & 59.8 & 61.0 & 64.0 & 200 \\
ACT & 6 & 14 & 59.8 & 61.5 & 64.0 & 200 \\
ACT & 6 & 16 & 59.1 & 61.0 & 59.0 & 200 \\
ACT & 4 & 20 & 58.5 & 59.8 & 61.0 & 200 \\
ACT & 6 & 18 & 58.5 & 60.4 & 57.5 & 200 \\
ACT & 10 & 10 & 59.8 & 62.5 & 59.0 & 200 \\
ACT & 10 & 14 & 58.5 & 61.5 & 50.0 & 200 \\
ACT & 10 & 18 & 53.0 & 60.4 & 52.0 & 200 \\
ACT & 10 & 22 & 47.5 & 59.1 & 49.0 & 200 \\
ACT & 14 & 18 & 47.5 & 60.4 & 46.5 & 200 \\
ACT & 16 & 16 & 47.5 & 61.0 & 40.0 & 200 \\
SmolVLA & 8 & 8 & 35.2 & 40.0 & 39.7 & 300 \\
SmolVLA & 8 & 12 & 40.0 & 30.4 & 37.0 & 300 \\
SmolVLA & 8 & 22 & 24.0 & 33.5 & 31.7 & 300 \\
SmolVLA & 8 & 32 & 28.0 & 24.8 & 22.0 & 300 \\
GR00T N1.5 & 2 & 2 & 67.0 & 55.0 & 68.7 & 300 \\
GR00T N1.5 & 3 & 3 & 73.0 & 61.0 & 76.3 & 300 \\
GR00T N1.5 & 7 & 9 & 73.5 & 75.8 & 75.0 & 300 \\
GR00T N1.5 & 5 & 11 & 73.5 & 74.5 & 75.3 & 300 \\
X-WAM & 16 & 16 & 73.8 & 66.3 & 75.8 & 240 \\
 
\bottomrule
\end{tabular}
\end{table}

\paragraph{Operating points of Fig.~2(a).}
For each cell, the standard error of the difference combines the binomial errors of the asynchronous cell and of the synchronous point. All 33 corrected cells lie within 1.96 standard errors of $S(d+E)$; 10 of the 26 uncorrected cells do not. The dashed lines in Fig.~2(a) are at $\pm7.3$ percentage points, 1.96 times the median standard error.

The pooled slopes are fitted as follows. Within each policy, cells are grouped by window end $n$, $d$ is centered within each group, and the difference from $S(d+E)$ is regressed on the centered $d$ by least squares. Per-policy slopes are combined with inverse bootstrap-variance weights. The fit uses all 54 corrected and 39 uncorrected cells, which include ACT cells not drawn in Fig.~2(a). \Cref{supp:tab:slopes} lists the per-policy slopes; the pooled slopes are $-1.76$ (95\% interval $[-1.97,-1.55]$) without and $-0.27$ ($[-0.45,-0.09]$) with correction. At a fixed window end, the corrected slope corresponds to a decrease of about 2.2 percentage points ($[0.7,3.6]$) as $d$ increases from 4 to 12.

\begin{table}[!htb]
\centering\footnotesize\setlength{\tabcolsep}{3.5pt}
\caption{Slope of the success gap to $S(d+E)$ per delay step (pp), with bootstrap standard errors and the number of cells.}
\label{supp:tab:slopes}
\begin{tabular}{@{}lcc@{}}
\toprule
Policy & Uncorrected & Corrected \\
\midrule
X-WAM & $-0.68\pm0.36$ (3) & $-0.04\pm0.29$ (5) \\
Cosmos Policy & $-1.30\pm0.22$ (5) & $-0.10\pm0.16$ (5) \\
GR00T N1.5 & $-2.81\pm0.36$ (5) & $-0.33\pm0.34$ (5) \\
$\pi_{0.5}$ & $-0.10\pm0.82$ (2) & $+0.10\pm0.77$ (2) \\
SmolVLA & $-1.24\pm0.23$ (6) & $-0.35\pm0.19$ (8) \\
ACT & $-2.51\pm0.18$ (18) & $-0.53\pm0.19$ (29) \\
\midrule
Pooled & $-1.76$ $[-1.97,-1.55]$ & $-0.27$ $[-0.45,-0.09]$ \\
\bottomrule
\end{tabular}
\end{table}

\section{Implementation and evaluation protocol}
\label{supp:protocol}

\subsection{Executor}
\label{supp:executor}

\paragraph{Correction.}
All six policies output incremental end-effector pose commands for an operational-space pose controller, together with a gripper command. All six use the same correction code. At hand-over $k$ the executor computes
$r=\lambda\sum_{i<d}(\hat a_i-u_{s_k+i})$ on the first six action dimensions, $\lambda=\tfrac12$: three translation increments and three rotation increments of the operational-space pose controller. $M$ selects these six dimensions; the gripper command and, on RoboCasa365, the base and torso commands are never modified. Both the prefix $\hat a_{0:d}$ of the new chunk and the issued commands $u$ are expressed in the command space of the environment controller; $u$ records the commands actually passed to the environment, after clipping and including earlier corrections.

\paragraph{Rotation and clipping.}
Rotation increments are corrected component-wise in the normalized command space, in the same way as translation increments. The remainder $r$ is initialized to the correction at the hand-over. At every executed step $t$ of a chunk, the executor forms $v_t=\hat a_t[{:}6]+r$, issues $u_t[{:}6]=\mathrm{clip}(v_t,\ell,h)$ with the controller limits $[\ell,h]$, and carries the clipped part $r\leftarrow v_t-u_t[{:}6]$ to the next step. The carried remainder is discarded at the next hand-over and at the end of an episode.

\paragraph{Delay injection and ordering.}
Delays are injected in logical control steps at 20\,Hz: a request issued at step $t$ becomes available at $t+d$, and simulation does not advance with the wall-clock duration of the request. When $E=d$, the executor issues the next request before executing the corrected first action, as in Algorithm~1, so the correction enters the next request's prefix.

\paragraph{Startup.}
Hand-overs whose prefix overlaps the startup segment are not corrected. \Cref{supp:tab:startup} lists the startup segment per policy; settling steps issue zero actions and do not count toward the step limit.

\begin{table}[!htb]
\centering\footnotesize\setlength{\tabcolsep}{3pt}
\caption{Startup segment and first corrected hand-over.}
\label{supp:tab:startup}
\begin{tabular}{@{}p{0.33\linewidth}p{0.42\linewidth}p{0.17\linewidth}@{}}
\toprule
Policy (benchmark) & Startup & First corrected chunk \\
\midrule
ACT (LIBERO-10) & 10 settling steps; null actions during the first $d$ steps; first chunk executes $[d,d{+}E)$ & 2nd \\
GR00T N1.5, SmolVLA, $\pi_{0.5}$ (LIBERO-10) & 10 settling steps; first chunk generated synchronously, executes $[0,E)$ & 3rd \\
Cosmos Policy (LIBERO-10) & 10 settling steps; first chunk executes $[0,d{+}E)$ & 3rd \\
X-WAM (RoboCasa) & first chunk generated synchronously, executes $[0,E)$ & 3rd \\
RoboCasa365, LIBERO-Dynamic & first chunk generated synchronously, executes $[0,E)$ & 3rd \\
\bottomrule
\end{tabular}
\end{table}

\subsection{Policies}
\label{supp:policies}

\Cref{supp:tab:policies} lists the checkpoints. All policies run at 20\,Hz control.

\begin{table*}[!tb]
\centering\footnotesize\setlength{\tabcolsep}{3pt}
\caption{Checkpoints, chunk length $H$, and sampling.}
\label{supp:tab:policies}
\begin{tabular}{@{}lp{0.5\linewidth}cl@{}}
\toprule
Policy & Checkpoint & $H$ & Sampling \\
\midrule
X-WAM & official RoboCasa checkpoint (\texttt{robocasa\_sft}) & 32 & 50 video + 10 action denoising steps \\
Cosmos Policy & \texttt{nvidia/Cosmos-Policy-LIBERO-Predict2-2B} & 16 & 5 steps \\
GR00T N1.5 & \texttt{liorbenhorin-nv/groot-libero\_10-64\_40000} (base \texttt{nvidia/GR00T-N1.5-3B}) & 16 & 4 steps \\
$\pi_{0.5}$ & openpi \texttt{pi05\_libero} & 10 & 10 Euler steps \\
SmolVLA & \texttt{HuggingFaceVLA/smolvla\_libero} & 50 & 10 steps \\
$\pi_{0.5}$ (RC365) & \texttt{robocasa365\_checkpoints}, \texttt{pi05\_pretrain\_human300}, 75k & 50 & official \\
GR00T N1.5 (RC365) & \texttt{robocasa365\_checkpoints}, \texttt{gr00t\_n1-5}, 120k & 16 & 4 steps \\
ACT & trained on LIBERO-10 (below) & 32 & single pass \\
\bottomrule
\end{tabular}
\end{table*}

\paragraph{ACT training.}
ACT is trained with the LeRobot implementation on the 500 LIBERO-10 demonstrations (137{,}782 frames), with two $128\times128$ camera views, an 8-dimensional state, and 7-dimensional actions, all normalized by mean and standard deviation. The model uses a ResNet-18 backbone initialized from ImageNet, 4 encoder layers and 1 decoder layer of width 512 with 8 heads, feed-forward width 3200, dropout 0.1, a 32-dimensional latent with KL weight 10, and chunk size 32 without temporal ensembling. Training uses AdamW with learning rate $10^{-5}$ (also for the backbone), weight decay $10^{-4}$, gradient clipping at 10, batch size 64, 12{,}500 steps, no data augmentation, and seed 13000.

\subsection{Evaluation}
\label{supp:evaluation}

\Cref{supp:tab:eval} lists initial states, episodes, delays, and episode limits. Each policy uses fixed environment seeds shared by all methods and delays; the LIBERO-10 policies are evaluated with three evaluation seeds.

\begin{table*}[!tb]
\centering\footnotesize\setlength{\tabcolsep}{3.5pt}
\caption{Evaluation conditions of the main comparisons (Table~1 and Table~3(b), \cref{supp:tab:dynamic}, and \cref{supp:tab:rc365}). Episodes are per method and delay. $^*$$d=0$ is included in the delay average.}
\label{supp:tab:eval}
\begin{tabular}{@{}lp{0.42\linewidth}ccc@{}}
\toprule
Benchmark / policy & Initial states & Episodes & Delays $d$ (steps) & Step limit \\
\midrule
LIBERO-10 / ACT & 20 sampled initial states per task & 600 & 1, 2, 3, 4, 6, 8, 12 & 520 \\
LIBERO-10 / GR00T N1.5 & 10 sampled initial states per task & 300 & 1, 2, 4, 6, 8 & 520 \\
LIBERO-10 / $\pi_{0.5}$ & official initial states 30--39 & 300 & 1, 3 & 520 \\
LIBERO-10 / SmolVLA & official initial states 30--39 & 300 & 1, 3, 6, 10, 15, 20 & 520 \\
LIBERO-10 / Cosmos Policy & official initial states 30--39 & 300 & 1, 4, 8 & 520 \\
RoboCasa / X-WAM & 24 tasks; three groups of 20 initial states per task & 1440 & 4, 8, 12 & official, 300--1000 \\
RoboCasa365 / $\pi_{0.5}$, GR00T N1.5 & 18 Atomic-Seen tasks; 10 initial states per task & 180 & 0, 1, 3, 5$^*$ & 450--1050 \\
LIBERO-Dynamic / $\pi_{0.5}$ & 40 tasks, initial states 20--24, 0.06\,m/s & 200 & 0--5 & 600 \\
LIBERO-Dynamic / Cosmos Policy & 10 tasks, initial states 20--24, two environment seeds & 100 & 1, 3, 5 & 600 \\
\bottomrule
\end{tabular}
\end{table*}

\paragraph{Execution lengths.}
The official defaults are $E=32-d$ for ACT, $E=16-d$ for GR00T N1.5 and Cosmos Policy, $E=5$ for $\pi_{0.5}$, $E=d$ for SmolVLA (its released configuration replans every step), and $E=16$ for X-WAM. FIT uses $E=16$ for ACT at $d\le8$ and $E=12$ at $d=12$ in Table~1 (\cref{supp:actrefit} lists the re-selected lengths); $E=9$ and $7$ for $\pi_{0.5}$ at $d=1$ and $3$; $E=20,20,20,15,30,30$ for SmolVLA at $d=1,3,6,10,15,20$; $E=24,20,16$ for X-WAM at $d=4,8,12$; and the official execution lengths for GR00T N1.5 and Cosmos Policy.

\paragraph{Statistics.}
Success is averaged over initial states, then with equal weight over seeds or groups, delays, and tasks. Differences are paired by delay, task, initial state, and seed. Intervals are 95\% percentile intervals from 5000 cluster-bootstrap resamples; the clusters are task-by-seed for GR00T N1.5, $\pi_{0.5}$, SmolVLA, and Cosmos Policy on LIBERO-10, tasks for ACT (10), X-WAM (24, paired within groups), RoboCasa365 (18), and LIBERO-Dynamic. Selected execution lengths are fixed within the bootstrap.

\paragraph{Request cost and call accounting.}
For X-WAM, Cosmos Policy, GR00T N1.5, $\pi_{0.5}$, and SmolVLA, the request cost $c_k$ in Eq.~(10) is measured per policy on one dedicated GPU with batch size 1, on 50 recorded observations, with 12 warm-up and 300 timed requests per method, interleaved across methods. The timed interval covers preprocessing, sampling with any guidance or selection, and postprocessing, and excludes the environment. The cost ratio is the median for the method divided by the median of a plain request of the same policy. Prefix correction and temporal ensembling use their measured ratios (0.998--1.019); our RTC implementation and the FreeBar variants use the ratio measured for the original implementation. ACT entries are request counts.

On LIBERO-10 and RoboCasa, a fixed-$E$ method is charged $1+\lfloor(T+d-1)/E\rfloor$ requests per episode of $T$ control steps after startup, counting failed episodes to the step limit and the request in flight at the end; for ACT, whose requests are issued at steps $0,E,2E,\ldots$, the count is $\lceil T/E\rceil$. For methods that choose $E$ per chunk, the count lies within one call of the logged value $q$, in $[q,q+1]$, and Table~1 reports the midpoint ($\dagger$). On RoboCasa365 and LIBERO-Dynamic, requests are counted as issued, $\lceil T/E\rceil$, and the cost ratios of the sampling-time baselines are measured on identical inputs or in matched episodes.

\subsection{Baselines}
\label{supp:baselines}

RTC and FreeBar are evaluated without prefix correction. Several baselines are adapted to the policies' interfaces: on X-WAM, TE issues one request per control step, and RTC and ChunkTrust apply guidance to the action tokens of the joint video--action denoiser; on Cosmos Policy, the sampling-time baselines access actions through the latent action encoding; FreeBar on X-WAM, $\pi_{0.5}$, and SmolVLA acts on the seven executed action dimensions.

\paragraph{Temporal ensembling (TE).}
A request is issued at every step ($E=1$). The executed action is the weighted average of all arrived chunks that cover the current step, with weight $\exp(-0.01\,i)$ for the $i$-th oldest chunk. Averaging is done on physical actions, and on normalized actions before postprocessing for ACT; gripper commands of GR00T N1.5 and $\pi_{0.5}$ are binarized after averaging.

\paragraph{RTC.}
Execution length $E=d$ in Table~1, with the first chunk executed synchronously; in \cref{supp:tab:handover}, RTC uses the $E$ of each operating point, and in \cref{supp:tab:rtcfit} the $E$ of FIT. Guidance weight $\min(\beta,(t^2+(1-t)^2)/(t(1-t)))$ with $\beta=5$; prefix weights 1 on $[0,d)$ and exponentially decaying afterwards. Guidance uses the full vector--Jacobian product through the network, with the error computed on the first seven action dimensions. The frozen prefix covers the overlapping steps. For X-WAM, GR00T N1.5, and SmolVLA it is the sequence of commands issued during inference, mapped to the policy's normalized action space; for $\pi_{0.5}$ it is the previous chunk's normalized prediction; for Cosmos Policy it is the previous prediction averaged over the 112 action-latent copies.

\paragraph{AutoHorizon.}
Bidirectional soft pointer with hold 0.3 and entropy quantile 0.9, using the action-to-action attention $\mathrm{att}[d{:},d{:}]$ of the third denoising pass; $E=\mathrm{clip}(\cdot,\max(1,d),H-d)$. For X-WAM, the softmax is taken over all keys before extracting the action block; for Cosmos Policy, attention of the 28 layers is aggregated over the action encoding.

\paragraph{ChunkTrust.}
Thompson sampling over candidate execution lengths, with RTC-style prefix guidance capped at 10. Candidates: $\{2,4,\ldots,12\}$ for X-WAM, $\{4,8,12,16\}$ for Cosmos Policy and GR00T N1.5, $\{2,4,6,8,10\}$ for $\pi_{0.5}$, and $\{10,20,\ldots,50\}$ for SmolVLA, clipped to $[\max(1,d),H-d]$.

\paragraph{FreeBar.}
Closed-form quadratic program with $\alpha=10$, multiplier clipped to $[0,5]$, and decay 3. Execution length 8 for X-WAM, Cosmos Policy, and GR00T N1.5, $\min(8,H-d)$ for $\pi_{0.5}$, and 16 for SmolVLA; for X-WAM, $\pi_{0.5}$, and SmolVLA it acts on the first seven action dimensions.

\end{document}